%% file: main.tex
\documentclass[10pt,letterpaper,twocolumn]{article}
\usepackage[T1]{fontenc}
\usepackage{times,microtype}
\usepackage[textwidth=7.05in,textheight=9.05in,columnsep=.26in]{geometry}
\usepackage[dvipsnames]{xcolor}
\usepackage{graphicx,amsmath,amssymb,booktabs,xspace}
\usepackage[numbers,sort&compress]{natbib}
\usepackage[font=small,labelfont=bf,labelsep=period]{caption}
\usepackage[shortlabels,inline]{enumitem}
\usepackage[hyphens]{url}
\input{preamble}
\definecolor{inkblue}{HTML}{214D62}
\usepackage[colorlinks,allcolors=inkblue,bookmarksnumbered=true]{hyperref}

\hypersetup{pdftitle={Shallow Training, Deep Gains: Scaling Reward Fine-Tuning Across Depths in Looped Models},
pdfauthor={Boshi Zhang, SiYuan Ma, Yudong Gao, Yutian Zhang, Fenghua Zhang, Xiaojin Huang, Runhan Huang}}
\renewcommand{\dbltopfraction}{.95}
\renewcommand{\textfraction}{.04}
\begin{document}
\twocolumn[{\begin{minipage}{\textwidth}
\centering
{\fontsize{20}{23}\selectfont\bfseries Shallow Training, Deep Gains:\par}
\vspace{3pt}
{\fontsize{17}{20}\selectfont Scaling Reward Fine-Tuning Across Depths in Looped Models\par}
\vspace{9pt}
{\large Boshi Zhang\textsuperscript{1,*,$\dagger$}\quad SiYuan Ma\textsuperscript{1,*}\quad Yudong Gao\textsuperscript{2,*}\\[3pt]
Yutian Zhang\textsuperscript{3}\quad Fenghua Zhang\textsuperscript{4}\quad Xiaojin Huang\textsuperscript{1}\quad Runhan Huang\textsuperscript{1}\par}
\vspace{6pt}
\textsuperscript{1}Tsinghua University\quad \textsuperscript{2}The Hong Kong University of Science and Technology\\
\textsuperscript{3}Zhejiang University\quad \textsuperscript{4}University of Southern California\\[3pt]
{\small * Equal contribution\qquad $\dagger$ Project lead (\href{mailto:boshizh@gmail.com}{boshizh@gmail.com})\par}
\vspace{9pt}
{\small\href{https://doczbs.github.io/ShallowTraining/}{Project website}\enspace\textperiodcentered\enspace
\href{https://github.com/DocZbs/ShallowTraining}{GitHub}\par}
\vspace{12pt}
\input{sec/overview-figure}\par
\vspace{11pt}
\begin{minipage}{.92\linewidth}
\input{sec/0_abstract}
\end{minipage}\par
\vspace*{20pt}
\end{minipage}}]
\input{sec/1_intro}
\input{sec/2_related}
\input{sec/3_method}
\input{sec/experiment-tables}
\input{sec/4_experiments}
\input{sec/conclusion}
\FloatBarrier
\pdfbookmark[1]{References}{references}
{\small\setlength{\bibsep}{2pt plus 1pt minus 0.5pt}\input{sec/references}}
\input{sec/appendix}
\end{document}

%% file: preamble.tex
\usepackage{tabularx}
\newcolumntype{Q}{>{\centering\arraybackslash}X}

\usepackage{needspace}
\usepackage{placeins}

\usepackage{colortbl}
\usepackage{tikz}

\makeatletter
\newcommand{\tablegray}{\noalign{\begingroup\color{black!5}%
  \hrule height\dimexpr\ht\@arstrutbox+\dp\@arstrutbox\relax
  \kern-\dimexpr\ht\@arstrutbox+\dp\@arstrutbox\relax
\endgroup}\rowcolor{black!5}}
\makeatother
\newcommand{\tablehead}[1]{{\bfseries\boldmath #1}}

%% file: sec/overview-figure.tex
\centering
\includegraphics[width=.94\linewidth]{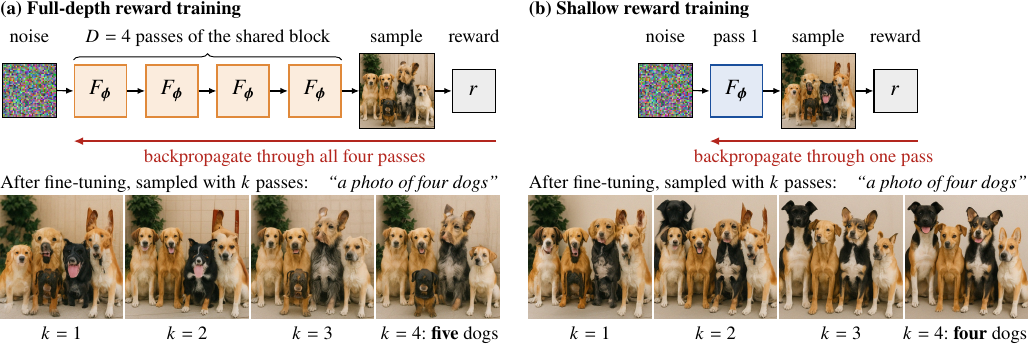}
\captionsetup{hypcap=false}
\captionof{figure}{\textbf{Shallow reward training, full-depth deployment.} Top: (a) Full uses all passes of shared block $F_{\boldsymbol{\phi}}$; (b) Shallow uses one. Both optimize a reward-based loss. Bottom: complete samples from each fine-tuned model at $k=1$--$4$ loops, using the same noise. Top thumbnails show pretrained-model samples.}
\label{fig:one-pass-reward}
\captionsetup{hypcap=true}
\vspace{2pt}

%% file: sec/0_abstract.tex
\begingroup

\renewenvironment{abstract}{\par\centerline{\large\bfseries Abstract}\par\nobreak\vspace{5pt}\noindent\ignorespaces}{\par}
\begin{abstract}
Looped models scale computation by repeatedly applying shared weights across depths, but reward fine-tuning typically pays for every pass used at deployment. We investigate whether improving a deep computation requires learning from equally deep rollouts. We evaluate mainstream open-weight looped models---including Looped-DiT, Ouro, Dory, Huginn, SenseNova-Loop, and LoopVL---across image generation, language reasoning, and vision--language understanding. Under matched training-time budgets, \textbf{shallow training outperforms full-depth training} in almost all primary image and language comparisons and remains competitive across additional seeds and rewards. Training at shallow depths with informative reward signals can unlock improvements at greater recurrent depths through shared weights. The effective training depth depends on whether shallow outputs provide informative reward signals. At deployment, reusing the trained core across all passes outperforms every single-position substitution on both image backbones. These gains extend across deployment depths and generalize beyond the training reward. Shallow reward fine-tuning thus offers a \textbf{plug-and-play approach to depth-scalable improvement}, without architectural changes or additional training objectives.
\end{abstract}
\endgroup

%% file: sec/1_intro.tex
\section{Introduction}
\label{sec:intro}

Scaling compute at test time can improve generation and reasoning: diffusion models take more denoising steps, language models produce longer chains of thought, and both families increasingly use a post-training stage in which a reward is optimized directly on the model's own samples. Looped models offer the same lever along a different axis. Instead of stacking more layers, they run one shared block of weights several times, so depth is chosen at inference rather than fixed at training, and the parameter count stays fixed while the effective depth grows. The idea goes back to Universal Transformers~\cite{universal} and ALBERT~\cite{albert}; recent instances expose multiple recurrent depths, from Looped-DiT~\cite{loopeddit}, which reuses five of its seventeen transformer blocks for up to eight passes per denoising step, to looped language models such as Ouro~\cite{ouro}, Dory~\cite{dory} and Huginn~\cite{huginn}, and vision--language models such as SenseNova-Loop and LoopVL, which repeat a shared block a chosen number of times per token. The loop count controls test-time compute: additional passes can improve sample quality, while increasing the recurrent computation.

{\clubpenalty=10000 Increasing recurrent depth raises the cost of reward fine-tuning: training at deployment depth pays for its recurrent computation at every update. Recent methods improve reward assignment within looped models. RLTT~\cite{rltt} samples from Ouro's terminal loop and distributes credit across its latent trajectory; LSRL~\cite{lsrl} decodes and grades intermediate Huginn states; Loopie~\cite{loopie} uses verifier-based outcome rewards. For diffusion alignment, Flow-GRPO~\cite{flowgrpo} reduces training denoising steps, MixGRPO~\cite{mixgrpo} confines stochastic sampling and optimization to a time window, TempFlow-GRPO~\cite{tempflow} and BranchGRPO~\cite{branchgrpo} restructure temporal credit, and DRaFT~\cite{draft} supports truncated backpropagation. These interventions act along the denoising trajectory rather than reducing recurrent depth within each network call.\par}

This paper asks whether reward learning must pay for the full computation used at deployment. When shallow outputs already provide informative reward differences, inexpensive rollouts can update the weights that every deeper pass reuses. The question is whether this update supports useful computation beyond the training depth. We compare shallow and full-depth training from the same base under matched training-time budgets, and evaluate both at the intended deployment depth. Shallow training improves the primary image and language results; weight-substitution controls connect these gains to repeated reuse, while independent benchmarks test whether they extend beyond the optimized reward. This changes where rewards are collected without changing the architecture or adding a cross-depth objective. Implementation details are in Appendix~\ref{sec:detailed-protocol}.

We study image generation with two Looped-DiT backbones, language reasoning with Ouro, Dory, and Huginn, and visual question answering with SenseNova-Loop and LoopVL. Across these settings, we compare training depths, test generalization beyond the optimized reward, and isolate how the trained weights \mbox{contribute at deployment}.

Our contributions are the following.
\begin{itemize}[leftmargin=*]
  \item \textbf{Shallow reward learning for deeper deployment.} We show that shallow reward fine-tuning improves deeper deployment and exceeds full-depth training in almost all primary image and language comparisons under matched training time.
  \item \textbf{Depth-scalable gains through shared-weight reuse.} We demonstrate that gains persist beyond the training depth. At fixed deployment depth, all-pass reuse exceeds every single-position substitution on both image backbones and Ouro, isolating the benefit of repeated reuse.
  \item \textbf{Shallow training benefits from reward-accessible behavior.} Our depth controls and analyses of response distributions show that shallow training is more effective when shallow rollouts already contain useful responses that rewards can distinguish and reinforce.
\end{itemize}

%% file: sec/2_related.tex
\section{Related work}
\label{sec:related}

\paragraph{Looped models and reward training.}
Weight sharing across depth goes back to Universal Transformers~\cite{universal} and ALBERT~\cite{albert}. Huginn~\cite{huginn}, Ouro~\cite{ouro} and Looped-DiT~\cite{loopeddit} expose intermediate exits through variable-depth training or deep supervision. Related work studies supervised depth curricula~\cite{retrofit}, elastic depth~\cite{loopformer}, depth scaling~\cite{deeploop}, looped mixture-of-experts (MoE) models~\cite{loopie}, and practical pretraining and conversion recipes~\cite{closingloop}. For reward training, LSRL and RLTT distribute credit across recurrent states, while Loopie uses sequence-level rewards (Table~\ref{tab:related-work}). We instead vary the depth at which reward rollouts are collected and measure transfer to a common, deeper deployment policy under matched training compute.

\noindent\begin{minipage}{\linewidth}
\centering
\captionsetup{hypcap=false}
\captionof{table}{\textbf{Related reward-training methods.}}
\label{tab:related-work}
\nocite{ddpo,imagereward,draft,flowgrpo,tempflow,diffusionnft,lsrl,rltt,loopie}
\begingroup
\small
\setlength{\tabcolsep}{3pt}
\renewcommand{\arraystretch}{1.10}
\begin{tabular*}{\linewidth}{@{}>{\raggedright\arraybackslash}p{\dimexpr .62\linewidth-\tabcolsep\relax}>{\raggedright\arraybackslash}p{\dimexpr .38\linewidth-\tabcolsep\relax}@{}}
\toprule
\tablegray
\tablehead{\textbf{Method (venue/year)}} & \tablehead{\textbf{Key strategy}}\\
\midrule
ReFL~\href{https://proceedings.neurips.cc/paper_files/paper/2023/hash/33646ef0ed554145eab65f6250fab0c9-Abstract-Conference.html}{(NeurIPS 2023)} & Late-step feedback\\
DDPO~\href{https://proceedings.iclr.cc/paper_files/paper/2024/hash/14f75513f0f1ca01de1e826b52e6b840-Abstract-Conference.html}{(ICLR 2024)} & Policy gradients\\
DRaFT~\href{https://arxiv.org/abs/2309.17400}{(ICLR 2024)} & Reward gradients\\
Flow-GRPO~\href{https://arxiv.org/abs/2505.05470}{(NeurIPS 2025)} & Fewer denoising steps\\
TempFlow-GRPO~\href{https://proceedings.iclr.cc/paper_files/paper/2026/hash/d75f561eaaf2cb754bc8d7e36d8af362-Abstract-Conference.html}{(ICLR 2026)} & Time-aware credit\\
DiffusionNFT~\href{https://arxiv.org/abs/2509.16117}{(ICLR 2026)} & Forward-process RL\\
LSRL~\href{https://aclanthology.org/2025.findings-emnlp.669/}{(Findings EMNLP 2025)} & Per-depth rewards\\
RLTT~\href{https://arxiv.org/abs/2602.10520}{(ICML 2026)} & Trajectory rewards\\
Loopie~\href{https://arxiv.org/abs/2607.16051}{(arXiv 2026.07)} & Outcome rewards\\
\bottomrule
\end{tabular*}
\endgroup
\end{minipage}\par\medskip

\paragraph{Reward fine-tuning of diffusion models.}
DDPO~\cite{ddpo} and Flow-GRPO~\cite{flowgrpo} use policy gradients from completed images; DRaFT~\cite{draft} backpropagates differentiable rewards, and ReFL~\cite{imagereward} scores a late clean-image prediction. Flow-GRPO reduces training denoising steps, while MixGRPO~\cite{mixgrpo}, TempFlow-GRPO~\cite{tempflow} and BranchGRPO~\cite{branchgrpo} restrict or reweight temporal credit. LRM~\cite{lpo}, Latent Reward Registers~\cite{lrr} and SURE~\cite{sure} score noisy states. Our reduction acts on recurrent \emph{depth}: each shallow rollout completes its denoising schedule and receives an image-level reward, without a noisy-state scorer. This complements our reduced-step sampler: depth changes the policy within each network call, with transfer through shared weights. We use the original guidance-free DiffusionNFT~\cite{diffusionnft} objective.

%% file: sec/3_method.tex
\section{Method}
\label{sec:method}
\providecommand{\gain}[2]{G(#1\,{\to}\,#2)}

A looped model maps input $x$ to output $y$ with shared recurrent weights $\boldsymbol{\phi}$ and remaining parameters $\boldsymbol{\psi}$, jointly $\boldsymbol{\theta}$.

\subsection{Problem Formulation}
\label{sec:formulation}
Each network call encodes context $c$ and applies the shared map $d$ times:
\begin{equation}
 \mathbf{h}_0=E(c),\qquad
 \mathbf{h}_{\ell}=F_{\boldsymbol{\phi}}(\mathbf{h}_{\ell-1},c),\quad \ell=1,\ldots,d.
 \label{eq:looped-computation}
\end{equation}
The readout uses $\mathbf{h}_d$; encoder and readout weights belong to $\boldsymbol{\psi}$. We denote deployment depth by $D$ and shallow training depth by $d_{\mathrm{s}}<D$ (Table~\ref{tab:model-inventory}).

Let $p_{\boldsymbol{\theta}}^{(d)}(y\mid x)$ be the complete-output distribution at depth $d$, $\mathcal{D}$ the training-input distribution, and $r(x,y)$ the reward. We optimize
\begin{equation}
 J_d(\boldsymbol{\theta})=
 \mathbb{E}_{x\sim\mathcal{D},\,y\sim p_{\boldsymbol{\theta}}^{(d)}(\cdot\mid x)}[r(x,y)].
 \label{eq:depth-reward}
\end{equation}
Full trains at $d=D$ and Shallow at $d=d_{\mathrm{s}}$; both deploy at $D$.

Let $\boldsymbol{\theta}_0$ denote the pretrained base, $\boldsymbol{\theta}_d$ the checkpoint trained at depth $d$, and $S_k(\boldsymbol{\theta})$ its held-out, higher-is-better score at evaluation depth $k$. We measure the resulting gain under a common evaluation protocol:
\begin{equation}
 \gain{d}{D}=S_D(\boldsymbol{\theta}_d)-S_D(\boldsymbol{\theta}_0).
 \label{eq:criteria}
\end{equation}
The held-out score may differ from the training reward; both methods are compared at $D$ (Appendix~\ref{sec:detailed-protocol}).

\subsection{From Shallow Rewards to Deep Computation}
\label{sec:motivation}
A shallow update changes the shared block used at every deployment pass (Fig.~\ref{fig:one-pass-reward}). Cheaper rollouts also permit more updates within a fixed budget. The update may help by producing a better first-pass state, improving later-pass computation, or both. Because later passes receive states absent from shallow rollouts, their benefit must be tested.

Both training algorithms use within-prompt reward differences; equal-reward groups provide no reward-advantage signal. Rare shallow success therefore limits learning with binary rewards, while graded rewards distinguish outputs that are partially correct.

\subsection{Reward Fine-Tuning and Experimental Design}
\label{sec:training-method}
We use DiffusionNFT~\cite{diffusionnft} for Looped-DiT and group relative policy optimization (GRPO)~\cite{grpo} for language and multimodal models, without an added cross-depth loss. Trainable parameters and backpropagation follow the model-specific recipes in Appendix~\ref{sec:detailed-protocol}. Full and Shallow follow the same checkpoint protocol (Appendix~\ref{sec:supp-other-rewards}).

Primary pairs share the base checkpoint, training prompts, reward, seed, and model-specific recipe; we vary recurrent rollout depth. Primary budgets match training GPU time; the equal-update ablation instead fixes the number of optimizer updates. Hardware accounting and supplementary controls are detailed in Appendix~\ref{sec:detailed-protocol}. Both models are evaluated at $D$ without further fine-tuning. We also evaluate on benchmarks and scorers absent from training.

To isolate reuse across passes, \emph{weight substitution} inserts the trained block $\boldsymbol{\phi}_{d_{\mathrm{s}}}$ at passes $\mathcal{P}\subseteq\{1,\ldots,D\}$ and uses the base block $\boldsymbol{\phi}_0$ elsewhere. Non-recurrent parameters stay fixed across interventions, at shallow-trained values for Ouro. Let $S_D^{\mathcal{P}}$ be its score at deployment depth $D$; its gain over the original base is $G_{\mathcal{P}}=S_D^{\mathcal{P}}-S_D(\boldsymbol{\theta}_0)$. For $\gain{d_{\mathrm{s}}}{D}>0$, the retained-gain ratio is
\begin{equation}
 \rho(\mathcal{P})=\frac{G_{\mathcal{P}}}{\gain{d_{\mathrm{s}}}{D}}.
 \label{eq:retained}
\end{equation}
In Eq.~\eqref{eq:retained}, \emph{all-pass} reuse has $\mathcal{P}=\{1,\ldots,D\}$ and $\rho=1$; \emph{first-only} uses $\mathcal{P}=\{1\}$ and \emph{later-only} uses $\mathcal{P}=\{2,\ldots,D\}$. These interventions share the fixed parameter background, so their gains are not additive.

We quantify shallow competence at depth $d$ by the ratio of its base score to the base score at deployment depth $D$:
\begin{equation}
 \kappa(d)=\frac{S_{d}(\boldsymbol{\theta}_{0})}{S_{D}(\boldsymbol{\theta}_{0})},
 \label{eq:competence}
\end{equation}
where $S_D(\boldsymbol{\theta}_0)>0$. Table~\ref{tab:depth-contrast} reports $\kappa$ as a percentage to examine when Shallow matches Full.

%% file: sec/experiment-tables.tex
\newcommand{\sig}{$^{*}$}

\newcommand{\ExperimentMainTable}{%
\begin{table*}[!t]
\centering
\caption{\textbf{Performance under matched training compute.} Scores at $D$; task accuracies are percentages. Bold marks the higher trained score. SenseNova uses a joint ChartQA--Geometry3K pair and a separate AI2D pair. Both LoopVL H800 adapters train on ChartQA and are also evaluated on held-out AI2D questions. B/16 cross-benchmark scores use the same GenEval-trained models at CFG 1; HPS and VQA are scaled by 100. Language task rows use the same checkpoints as their suite means; complete task scores appear in Appendix Table~\ref{tab:supp-per-task}.}
\label{tab:main-results}\label{tab:reward-generalization}
\label{tab:supp-per-task-image}
\begingroup\small
\setlength{\tabcolsep}{4pt}\renewcommand{\arraystretch}{1.10}
\begin{tabularx}{\linewidth}{@{}llQQQQQ|Q@{}}
\toprule
\tablegray
 & & \multicolumn{2}{c}{\tablehead{Depth}} & \multicolumn{2}{c}{\tablehead{Base}} & \multicolumn{2}{c}{\tablehead{Fine-tuned models at $D$}}\\
\cmidrule(lr){3-4}\cmidrule(lr){5-6}\cmidrule(l){7-8}
\tablegray
\tablehead{Model} & \tablehead{Task} & \tablehead{$d_{\mathrm{s}}$} & \tablehead{$D$} & \tablehead{at $d_{\mathrm{s}}$} & \tablehead{at $D$} & \tablehead{Full} & \tablehead{Shallow}\\
\midrule
\tablegray
\multicolumn{8}{@{}l}{\tablehead{Image generation}}\\
Looped-DiT B/16 & GenEval & 1 & 4 & 76.0 & 80.1 & 81.0 & \textbf{83.6}\\
 & DPG-Bench & 1 & 4 & 75.5 & 77.1 & 79.0 & \textbf{81.4}\\
 & T2I-CoReBench & 1 & 4 & 38.4 & 41.9 & 43.5 & \textbf{45.8}\\
 & PickScore & 1 & 4 & 22.5 & 23.1 & 23.0 & \textbf{23.2}\\
 & HPSv2.1 & 1 & 4 & 27.8 & 29.7 & 29.3 & \textbf{30.1}\\
 & VQAScore & 1 & 4 & 87.1 & 89.0 & 89.3 & \textbf{89.6}\\
 & Qwen3-VL & 1 & 4 & 89.8 & 92.4 & 92.8 & \textbf{94.5}\\
\midrule
\tablegray
\multicolumn{8}{@{}l}{\tablehead{Language}}\\
Ouro-1.4B & Seven-task mean & 2 & 4 & 59.6 & 69.5 & 75.6 & \textbf{76.8}\\
 & MATH-500 & 2 & 4 & 68.2 & 75.6 & 84.8 & \textbf{87.8}\\
 & IFEval & 2 & 4 & 22.2 & 31.8 & 37.0 & \textbf{42.6}\\
\midrule
Dory-4B & Seven-task mean & 1 & 2 & 78.1 & 81.5 & 90.4 & \textbf{91.7}\\
 & MATH-500 & 1 & 2 & 80.4 & 84.4 & 92.8 & \textbf{94.0}\\
 & MBPP & 1 & 2 & 74.2 & 77.4 & 83.4 & \textbf{87.8}\\
 & IFEval & 1 & 2 & 62.4 & 61.4 & 83.8 & \textbf{87.0}\\
\midrule
Huginn-3.5B & Five-task mean & 16 & 32 & 20.8 & 21.1 & 31.7 & \textbf{35.3}\\
\midrule
\tablegray
\multicolumn{8}{@{}l}{\tablehead{Vision--language}}\\
SenseNova-9B & ChartQA & 1 & 2 & 44.5 & 76.3 & 87.2 & \textbf{88.7}\\
 & Geometry3K & 1 & 2 & 0.5 & 62.7 & \textbf{68.7} & 64.0\\
 & Joint mean & 1 & 2 & 22.5 & 69.5 & \textbf{77.9} & 76.3\\
 & AI2D & 1 & 2 & 39.2 & 83.6 & 83.4 & \textbf{85.5}\\
\midrule
LoopVL-1B & ChartQA & H2L2 & H2L3 & 65.7 & 76.3 & 76.3 & \textbf{77.3}\\
 & AI2D & H2L2 & H2L3 & 63.5 & 75.2 & 72.5 & \textbf{75.5}\\
\bottomrule
\end{tabularx}
\endgroup
\end{table*}}

\newcommand{\ExperimentWeakBaseTable}{%
\setlength{\heavyrulewidth}{0.6pt}
\setlength{\lightrulewidth}{0.3pt}
\centering
\captionof{table}{\textbf{Varying shallow training depth.} $\kappa(d_{\mathrm{s}})$ is the base score at $d_{\mathrm{s}}$ relative to $D$. Scores at $D$; bold: the higher trained score.}
\label{tab:depth-contrast}
\begingroup
\small
\setlength{\tabcolsep}{3pt}
\renewcommand{\arraystretch}{1.04}
\begin{tabularx}{\linewidth}{@{}cQQQ|Q@{}}
\toprule
\tablegray
\tablehead{$d_{\mathrm{s}}$} & \tablehead{$\kappa(d_{\mathrm{s}})$} & \tablehead{Base} & \tablehead{Full} & \tablehead{Shallow}\\
\midrule
\tablegray
\multicolumn{5}{@{}l}{\tablehead{\textbf{Ouro-1.4B}, $D=4$}}\\
1 & 21.6\% & 69.5 & \textbf{75.6} & 75.0\\
2 & 85.7\% & 69.5 & 75.6 & \textbf{76.8}\\
\midrule
\tablegray
\multicolumn{5}{@{}l}{\tablehead{\textbf{Huginn-3.5B}, $D=32$}}\\
4 & 11.8\% & 21.1 & \textbf{31.7} & 13.7\\
$8$ & 38.4\% & 21.1 & \textbf{31.7} & 30.2\\
16 & 98.6\% & 21.1 & 31.7 & \textbf{35.3}\\
\bottomrule
\end{tabularx}
\endgroup
}

\newcommand{\ExperimentCombinedTable}{%
\begin{table}[!t]
\centering
\caption{\textbf{Optimization and dense-reward ablations.} $D=4$, CFG 1; B/16 unless labeled B/32. (a) Equal-update control. (b) VQAScore training at matched time, final checkpoints. HPS, VQA, Qwen3-VL, and BLIP-VQA are scaled by 100. Bold marks the best trained score within each comparison.}
\label{tab:equal-updates}\label{tab:reward-controls}\label{tab:reward-replications}
\label{tab:dense-independent}\label{tab:dense-ablation}\label{tab:dense-depth}\label{tab:dense-retraining}
\begingroup\small
\setlength{\tabcolsep}{3pt}\renewcommand{\arraystretch}{1.08}
\raggedright\textbf{(a) Equal-update control}\par\vspace{3pt}
\begin{minipage}[t]{\linewidth}
\begin{tabularx}{\linewidth}{@{}lQQ|Q@{}}
\toprule\tablegray
\multicolumn{4}{@{}l}{\tablehead{GenEval training: 400 updates}}\\
\tablegray
\tablehead{Evaluator} & \tablehead{Base} & \tablehead{Full} & \tablehead{Shallow}\\
\midrule
GenEval & 80.13 & 82.79 & \textbf{83.60}\\
DPG-Bench & 77.05 & 79.94 & \textbf{81.39}\\
T2I-CoReBench & 42.29 & 44.28 & \textbf{46.21}\\
\bottomrule
\end{tabularx}
\end{minipage}\par\vspace{6pt}
\textbf{(b) Dense-reward ablation}\par\vspace{3pt}
\setlength{\tabcolsep}{2pt}
\begin{tabularx}{\linewidth}{@{}Xr@{\hspace{9pt}}r@{\hspace{9pt}}r@{\hspace{7pt}}|@{\hspace{7pt}}r@{}}
\toprule\tablegray
\tablehead{Metric} & \tablehead{Base} & \tablehead{Dense-shared} & \tablehead{Dense-own} & \tablehead{Shallow}\\
\midrule
VQA & 65.46 & 67.54 & 66.33 & \textbf{69.15}\\
PickScore & 20.55 & 20.69 & 20.51 & \textbf{20.90}\\
HPS & 25.51 & 25.96 & 25.24 & \textbf{27.47}\\
GenEval & 80.13 & \textbf{80.61} & 79.11 & 79.89\\
CoReBench & 42.29 & 44.75 & 43.30 & \textbf{45.26}\\
Qwen3-VL & 92.19 & \textbf{92.85} & 92.14 & 92.37\\
BLIP-VQA & 29.16 & 30.71 & 29.85 & \textbf{31.90}\\
\bottomrule
\end{tabularx}
\endgroup
\end{table}}

\newcommand{\AppendixCompleteControls}{%
\begin{table*}[!t]
\centering
\caption{\textbf{Complete cross-benchmark and equal-update results.} Looped-DiT at $D=4$, CFG 1. GenEval-trained models in both panels. Matched time except (b), which fixes 400 updates. HPS = HPSv2.1, VQA = VQAScore (both $\times100$). Bold: best trained score. Protocols: Appendix~\ref{sec:detailed-protocol}.}
\label{tab:reward-generalization-complete}
\label{tab:equal-updates-complete}
\label{tab:dense-ablation-complete}\label{tab:dense-depth-complete}
\label{tab:reward-controls-complete}\label{tab:reward-replications-complete}\label{tab:dense-retraining-complete}
\begingroup\small
\setlength{\tabcolsep}{3pt}
\renewcommand{\arraystretch}{1.04}
\raggedright\noindent\textbf{(a) Generalization beyond the training reward}\par\vspace{2pt}
\begin{tabular*}{\linewidth}{@{\extracolsep{\fill}}lrr|r@{\hspace{10pt}}rr|r@{}}
\toprule
\tablegray
 & \multicolumn{3}{c}{\tablehead{B/16}} & \multicolumn{3}{c}{\tablehead{B/32}}\\
\cmidrule(lr){2-4}\cmidrule(l){5-7}
\tablegray
\tablehead{Evaluator} & \tablehead{Base} & \tablehead{Full} & \tablehead{Shallow} & \tablehead{Base} & \tablehead{Full} & \tablehead{Shallow}\\
\midrule
DPG-Bench & 77.1 & 79.0 & \textbf{81.4} & 79.5 & \textbf{79.9} & 79.5\\
T2I-CoReBench & 41.9 & 43.5 & \textbf{45.8} & 37.1 & 37.1 & \textbf{38.0}\\
PickScore & 23.1 & 23.0 & \textbf{23.2} & 22.5 & \textbf{22.7} & \textbf{22.7}\\
HPS & 29.7 & 29.3 & \textbf{30.1} & 28.1 & \textbf{28.7} & 28.3\\
VQA & 89.0 & 89.3 & \textbf{89.6} & 86.5 & \textbf{87.4} & 87.0\\
Qwen3-VL & 92.4 & 92.8 & \textbf{94.5} & 92.4 & \textbf{93.9} & 93.7\\
\bottomrule
\end{tabular*}
\par\vspace{4pt}
\begin{minipage}[t]{\textwidth}
\raggedright\textbf{(b) Update-controlled ablation}\par\vspace{2pt}
\begin{tabular*}{\linewidth}{@{\extracolsep{\fill}}llrrr@{}}
\toprule
\tablegray
\tablehead{Model} & \tablehead{Method} & \tablehead{GenEval} & \tablehead{DPG} & \tablehead{CoRe}\\
\midrule

B/16 & Base & 80.13 & 77.05 & 42.29\\
 & Full & 82.79 & 79.94 & 44.28\\
 & \textbf{Shallow} & \textbf{83.60} & \textbf{81.39} & \textbf{46.21}\\
\midrule
B/32 & Base & 76.08 & 79.54 & 36.49\\
 & Full & 80.27 & \textbf{80.38} & \textbf{37.59}\\
 & \textbf{Shallow} & \textbf{81.44} & 79.49 & 37.34\\

\bottomrule
\end{tabular*}

\end{minipage}

\endgroup
\end{table*}}

\newcommand{\ExperimentReuseTable}{%
\begin{table}[!t]
\vspace{5pt}
\centering
\caption{\textbf{Reusing the trained core across passes.} $D=4$, one training seed. (a) First-two versus last-two reuse; (b) single-position reuse; (c) prefix reuse. Compare scores within each panel; bold marks the best.}
\label{tab:parameter-reuse}
\begingroup\small
\setlength{\tabcolsep}{2pt}\renewcommand{\arraystretch}{1.08}
\begin{tabular*}{\linewidth}{@{\extracolsep{\fill}}lrrrr@{}}
\toprule
\tablegray
\multicolumn{5}{l}{\tablehead{(a) First vs. Later Ablation (two passes each)}}\\
\tablegray
\tablehead{Model} & \tablehead{Base} & \tablehead{First two} & \tablehead{Last two} & \tablehead{All}\\
\midrule
B/16 & 80.1 & 81.3 & 82.2 & \textbf{83.6}\\
B/32 & 75.6 & 79.5 & 78.6 & \textbf{81.1}\\
Ouro-1.4B & 69.7 & 72.9 & 74.2 & \textbf{75.1}\\
\bottomrule
\end{tabular*}
\par\smallskip
\begin{minipage}[t]{0.49\linewidth}
\textbf{(b) Pluggability}\par\vspace{2pt}
\setlength{\tabcolsep}{1pt}
\begin{tabular*}{\linewidth}{@{\extracolsep{\fill}}lrrr@{}}
\toprule\tablegray
\tablehead{Pass} & \tablehead{B/16} & \tablehead{B/32} & \tablehead{Ouro}\\
\midrule
Base & 80.1 & 76.1 & 69.7\\
1 & 81.1 & \textbf{78.8} & 72.0\\
2 & 81.2 & 77.1 & 71.3\\
3 & 81.0 & 77.0 & 71.6\\
4 & \textbf{81.7} & 77.7 & \textbf{73.1}\\
\bottomrule
\end{tabular*}
\end{minipage}\hfill
\begin{minipage}[t]{0.49\linewidth}
\textbf{(c) Depth scalability}\par\vspace{2pt}
\setlength{\tabcolsep}{1pt}
\begin{tabular*}{\linewidth}{@{\extracolsep{\fill}}lrrr@{}}
\toprule\tablegray
\tablehead{Passes} & \tablehead{B/16} & \tablehead{B/32} & \tablehead{Ouro}\\
\midrule
Base & 80.1 & 76.1 & 69.7\\
1 & 81.1 & 78.8 & 72.0\\
1--2 & 81.3 & 79.3 & 72.9\\
1--3 & 82.3 & 80.4 & 73.4\\
1--4 & \textbf{83.6} & \textbf{81.4} & \textbf{75.1}\\
\bottomrule
\end{tabular*}
\end{minipage}
\endgroup
\end{table}}

%% file: sec/4_experiments.tex
\section{Experiments}
\label{sec:experiments}

\setlength{\textfloatsep}{7pt plus 2pt minus 2pt}
\setlength{\floatsep}{6pt plus 2pt minus 2pt}
\setlength{\dbltextfloatsep}{7pt plus 2pt minus 2pt}
\setlength{\dblfloatsep}{6pt plus 2pt minus 2pt}

\subsection{Experimental Setup}
\label{sec:experimental-setup}
\input{sec/experiment-floats}
\ExperimentMainTable

We evaluate two Looped-DiT image generators (B/16 and B/32), three language models (Ouro-1.4B, Dory-4B, and Huginn-3.5B), and two vision--language models (SenseNova-Loop-9B-Preview and LoopVL-1B). Table~\ref{tab:model-inventory} gives the recurrent depths for each model. For GenEval, we train on synthetic prompts drawn from its templates after excluding benchmark matches. At evaluation, we generate four images for each of 553 held-out prompts with 100 Euler steps and classifier-free guidance (CFG) set to 1. The reported score weights the six prompt categories equally. For language models, we score one answer per question and average accuracy across tasks.

The primary comparisons fix training GPU time within each model pair and evaluate both checkpoints at the same deployment depth. GenEval and the dense-reward ablation use final checkpoints. GenEval has two training seeds per backbone. The GenEval entry in Table~\ref{tab:main-results} reports the primary seed, and the GenEval depth curves average both seeds. Each language and multimodal configuration uses one training seed. We use paired 95\% bootstrap intervals over evaluation items to assess differences. For accuracy, Shallow meets the matching criterion if the lower bound on Shallow minus Full exceeds $-1$ percentage point (Appendix~\ref{sec:detailed-protocol}).

\input{sec/experiment-floats-results}
\input{sec/experiment-floats-reuse}
\ImageExamples
\subsection{Shallow versus Full-Depth Training}
\label{sec:matched-compute}
We first ask how much depth Looped-DiT needs to learn from a finished image.

\subsubsection{Performance at Deployment Depth}
\label{sec:main-comparison}
We train Shallow with one pass of the shared block per denoising step and Full with four, then run both at four passes per step for evaluation. With the same training time, Shallow leads Full by 2.6 GenEval points on B/16 (Table~\ref{tab:main-results}). Some of the gain comes from getting object counts and positions right. For the prompt asking for a cell phone to the right of a chair, Shallow draws the two objects in the requested arrangement (Fig.~\ref{fig:showcase}). Across both training seeds, Shallow scores higher than Full on both backbones. On the second B/16 seed, the paired interval supports a match and includes zero (Appendix Tables~\ref{tab:verdicts} and~\ref{tab:supp-per-tag}).

\RewardDistributions
Because the GenEval detector also supplies the training reward, we check the result in two ways. We ask a separate vision--language judge to score the original images, and we generate new images for DPG-Bench and T2I-CoReBench, where prompts combine several requirements. All three comparisons favor Shallow on B/16. B/32 improves on T2I-CoReBench as well, but Full scores higher on DPG-Bench. The B/16 gain thus carries over more consistently when we change how we judge a generation (Appendix Table~\ref{tab:reward-generalization-complete}(a)).

For language models, we train on the reward for a completed answer and restore each model's usual depth at test time. Ouro, Dory, and Huginn all achieve higher mean accuracy with shallow training (Table~\ref{tab:main-results}). On Dory the improvement extends to both writing code and following instructions. Huginn shows the largest gain even though we use only half its deployment depth during training (Appendix Table~\ref{tab:supp-per-task}).

The vision--language results bring out a difference between tasks. On LoopVL, both H800 adapters train on ChartQA. The shallow-trained adapter scores higher on charts and answers more of the held-out AI2D diagram questions correctly at the common deployment depth (Appendix Table~\ref{tab:verdicts-mm}). On SenseNova, Shallow also scores higher on the separately trained diagram task. Its joint chart-and-geometry checkpoint reveals a limit. That checkpoint does better than Full on chart reading but falls far enough behind on geometry that Full leads on their mean. We examine what the model can already solve on each task in Sec.~\ref{sec:transfer-conditions}.

\subsubsection{Training Budgets and Rewards}
\label{sec:reward-ablations}
\OtherRewardTable
\ExperimentCombinedTable
A one-pass image rollout is cheaper, so Shallow takes more optimizer steps in the time allotted. We let Full continue until it has taken just as many. Full closes much of the original GenEval gap on B/16. Even with that extra training time, Shallow still matches Full on GenEval on both backbones. The independent compositional benchmarks favor Shallow on B/16 and Full on B/32 (Table~\ref{tab:equal-updates}(a), Appendix Table~\ref{tab:equal-updates-complete}(b)).

\PredictionMaps
\DepthCurves
\ResponseBudgetTable
We then change the reward itself. For each reward in Table~\ref{tab:reward-depth}, we train a fresh pair and score held-out generations at deployment depth. Shallow improves on the pretrained model with every reward on both backbones, and it usually scores higher than Full. PickScore lets us see whether a few captions account for that improvement. In Fig.~\ref{fig:second-reward-dist}, each caption contributes one gain over Base. The median stays positive at every depth we test, including when an independent preference model, HPSv2.1, scores the images (Appendix~\ref{sec:supp-other-rewards}).

VQAScore lets us ask a different question. If the reward is useful after one pass, does it help to supply it at every depth? We first follow a full-depth trajectory and branch at the final denoising step to score the image from each exit. The shallow exits then inherit a noisy input produced by the full-depth sampler. To give each exit the inputs it would encounter on its own, we also run a separate trajectory at each depth from the same initial noise. Within the same time budget, one-pass training gives the highest held-out VQAScore and performs best on most independent measures. The shared-trajectory variant does better on GenEval and under the Qwen judge (Table~\ref{tab:dense-ablation}(b)).

\ExperimentReuseTable
Shorter training rollouts might also change how long a language model spends answering a question. We therefore generate fresh answers from the same checkpoints at several token limits. Even when allowed longer answers, the shallow-trained Ouro and Dory use fewer tokens than Full while meeting the accuracy matching criterion. Huginn behaves differently. At the common token cap in Table~\ref{tab:response-efficiency}, Shallow solves more questions and writes answers about twice as long (Appendix~\ref{sec:token-budget}).

\subsection{The Trained Block Improves Later Passes}
\label{sec:parameter-reuse}
\input{sec/experiment-float-competence}
A better first pass could explain why a model trained at one pass generates better images at four. If so, using the pretrained block for the first two passes should remove that advantage. We keep those passes and the rest of the image model at their pretrained weights and insert the trained block only for the last two passes of each denoising step. GenEval on B/16 still rises by 2.1 points over Base (Table~\ref{tab:parameter-reuse}(a)). During one-pass training the block takes its input directly from the encoder. Here it first sees a state that the pretrained block has already processed twice, and the image score still improves. Placing the trained weights early also helps. The paired test leaves open which placement is better.

We next give the trained block a single position of its own. Its best position differs across the image backbones. On Ouro, where the weights outside the block stay fixed at their trained values, the last position scores highest. The more consistent effect comes from reusing the block. Each model scores higher with the trained weights at every pass than at its best single position (Table~\ref{tab:parameter-reuse}(b)). We can follow this gain by replacing the pretrained weights one pass at a time, starting at the first. Mean scores rise with each replacement even though inference always runs to the same depth. The paired tests resolve the gain across the full sweep on both image models and the last replacement on Ouro (Table~\ref{tab:parameter-reuse}(c), Appendix~\ref{sec:additional-results}).

\CompetenceTable
To see what the block changes during denoising, we give Base and Shallow the same noisy image. This holds the input fixed long enough to compare their predictions before the samplers take different paths. The one-pass update still changes the prediction when we call the block repeatedly (Fig.~\ref{fig:reuse-depth}). A change in the prediction alone tells us little about the quality of the resulting image. We therefore let each sampler finish, keeping the denoising schedule fixed and varying only the number of block passes per step. Shallow reaches the GenEval score of four-pass Base in two passes. At eight passes, Shallow still has a higher mean than Full on B/16, while the B/32 means are level (Fig.~\ref{fig:depth-front}).

\subsection{When Does Shallow Training Work?}
\label{sec:transfer-conditions}
Huginn gives a counterexample to the idea that the cheapest rollout is always the best one to train on. At four passes the pretrained model rarely answers correctly. Training there leaves Huginn less accurate than Base even after we restore its full inference depth. At sixteen passes Base already solves nearly as many problems as it does at full depth, and training there gives the strongest checkpoint in the sweep (Table~\ref{tab:depth-contrast}). Ouro reaches a useful depth much earlier. Its second pass brings many more correct answers within reach, and training at that depth improves deployment accuracy over one-pass training.

SenseNova lets us hold the training depth and the checkpoint fixed while changing the question. Before training, a single pass often suffices to read a chart. On geometry, that same model solves almost nothing in one pass but nearly two thirds of the questions in two (Table~\ref{tab:main-results}). A single-pass rollout thus gives the chart verifier correct answers to reward much more often than it gives the geometry verifier.

We follow the same questions at both depths in Fig.~\ref{fig:shallow-competence}. On the selected charts, correct answers appear among the one-pass samples before training and become more frequent at both depths afterward. On the bar chart in panel (a), Base undercounts the blue bars at deployment and Shallow gives the correct total. On the selected geometry questions, the first correct one-pass samples appear only after training. Judged at that depth alone, the update looks promising. Yet at two passes the model now solves those same questions less often. On the angle problem, for example, Base already gave the right angle before training and Shallow loses it.

These outcomes matter for how we choose rollout depth. A binary verifier gives the same reward to every wrong completion of a question. When a shallow model occasionally finds the answer, that success gives the update a direction. With the graded GenEval reward, even a misplaced object can earn credit if it is the object the prompt asked for. We would therefore inspect a few groups of shallow outputs to see which differences the reward can pick up, and follow those prompts at deployment depth to see which solutions training preserves.

%% file: sec/experiment-floats.tex
\begin{table}[!ht]
\centering
\caption{\textbf{Model families and recurrent depths.} Training depths cover shallow and deeper controls; evaluation uses depth $D$. T2I: text-to-image; VLM: vision--language; LLM: language. $^\dagger$H$a$L$b$: $a$ outer and $b$ inner passes.}
\label{tab:model-inventory}
\begingroup
\small
\setlength{\tabcolsep}{3pt}
\renewcommand{\arraystretch}{1.18}
\begin{tabular*}{\linewidth}{@{}>{\raggedright\arraybackslash}p{\dimexpr 0.39\linewidth-2.340\tabcolsep\relax}>{\raggedright\arraybackslash}p{\dimexpr 0.14\linewidth-0.840\tabcolsep\relax}>{\centering\arraybackslash}p{\dimexpr 0.28\linewidth-1.680\tabcolsep\relax}>{\centering\arraybackslash}p{\dimexpr 0.19\linewidth-1.140\tabcolsep\relax}@{}}
\toprule
\tablegray
\tablehead{\textbf{Model}} & \tablehead{\textbf{Type}} & \tablehead{\textbf{Train depth}} & \tablehead{\textbf{Eval.}\ $D$}\\
\midrule
\href{https://arxiv.org/abs/2609.40305}{Looped-DiT} & T2I & 1, 4, 8 & 4\\
\midrule
\href{https://huggingface.co/sensenova/SenseNova-Loop-9B-Preview}{SenseNova-9B} & VLM & 1, 2 & 2\\
\href{https://github.com/Tier-Flow/LoopVL}{LoopVL-1B}$^\dagger$ & VLM & H2L2, H2L3 & H2L3\\
\midrule
\href{https://arxiv.org/abs/2510.25741}{Ouro-1.4B} & LLM & 1, 2, 4 & 4\\
\href{https://arxiv.org/abs/2611.03998}{Dory-4B} & LLM & 1, 2 & 2\\
\href{https://proceedings.neurips.cc/paper_files/paper/2025/hash/3b01972cf31e6fa0fe29e4b8b5c2a0a1-Abstract-Conference.html}{Huginn-3.5B} & LLM & 4, 8, 16, 32 & 32\\
\bottomrule
\end{tabular*}
\endgroup
\end{table}

%% file: sec/experiment-floats-results.tex
\newcommand{\ImageExamples}{%
\begin{figure*}[!t]
\centering
\includegraphics[width=\linewidth]{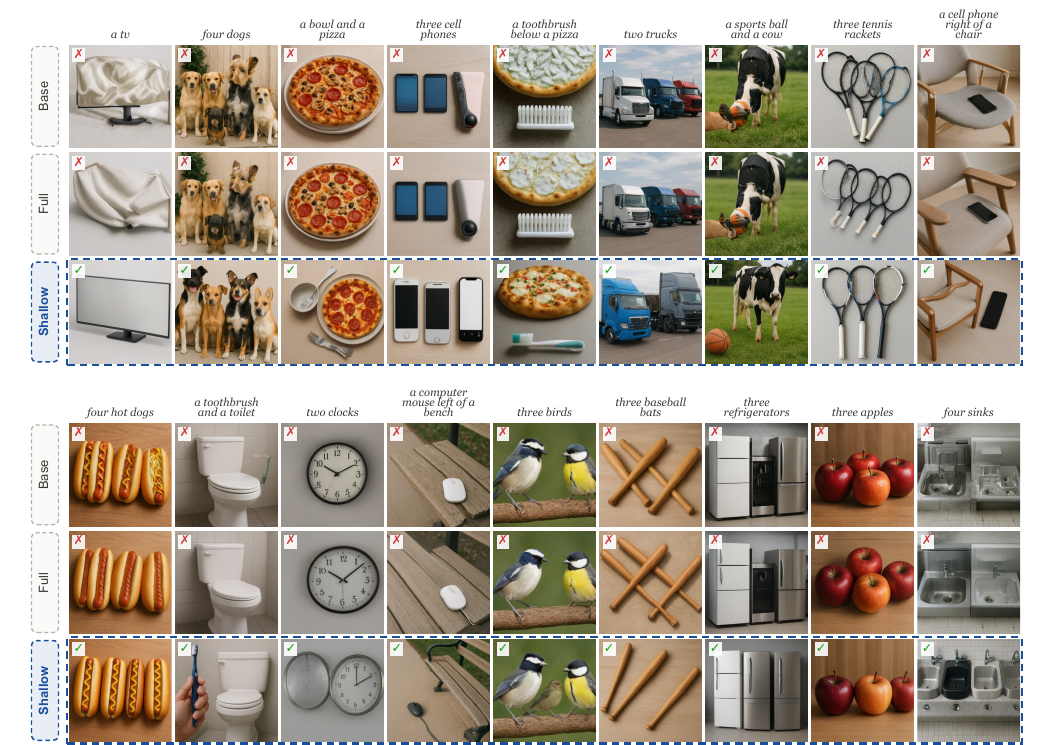}
\caption{\textbf{Selected compositional corrections at deployment depth.} B/16, four passes, CFG 1, matched training time and generation seeds. Examples show cases where only Shallow is correct under GenEval; marks indicate detector verdicts.}
\label{fig:showcase}
\end{figure*}
}

\newcommand{\RewardDistributions}{%
\begin{figure}[!t]
\centering
\includegraphics[width=\columnwidth]{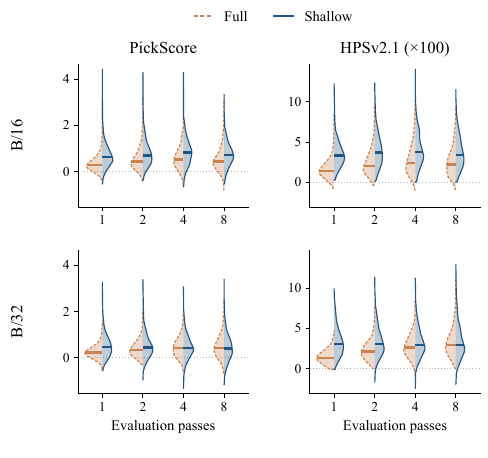}
\caption{\textbf{Gains under PickScore training.} Per-prompt gains over Base at each evaluation depth. Split violins show Full (left) and Shallow (right); ticks mark medians. HPSv2.1 independently evaluates the PickScore-trained checkpoints.}
\label{fig:second-reward-dist}
\end{figure}
}

\newcommand{\OtherRewardTable}{%
\begin{table}[!t]
\centering\small
\caption{\textbf{Training with other rewards.} Held-out training-reward scores at $D=4$, CFG 1, matched training time. HPSv2.1, VQAScore, and BLIP-VQA are scaled by 100. All Shallow scores exceed Base; bold marks the higher trained score. Evaluation and checkpoint protocols appear in Appendix~\ref{sec:supp-other-rewards}.}
\label{tab:reward-depth}
\setlength{\tabcolsep}{1pt}\renewcommand{\arraystretch}{1.10}
\begin{tabularx}{\linewidth}{@{}lQQ|Q@{\hspace{10pt}}QQ|Q@{}}
\toprule
\tablegray
 & \multicolumn{3}{c}{\tablehead{B/16}} & \multicolumn{3}{c}{\tablehead{B/32}}\\
\cmidrule(lr){2-4}\cmidrule(l){5-7}
\tablegray
\tablehead{Reward} & \tablehead{Base} & \tablehead{Full} & \tablehead{Shallow} & \tablehead{Base} & \tablehead{Full} & \tablehead{Shallow}\\
\midrule
PickScore & 20.54 & 21.14 & \textbf{21.39} & 20.03 & 20.48 & \textbf{20.52}\\
HPSv2.1 & 25.51 & \textbf{29.51} & 28.07 & 23.35 & 26.79 & \textbf{27.34}\\
Aesthetic & 5.75 & 6.18 & \textbf{6.41} & 5.63 & 5.93 & \textbf{5.99}\\
VQAScore & 65.46 & 67.87 & \textbf{68.46} & 63.90 & 65.28 & \textbf{65.57}\\
CLIPScore & 26.01 & 26.47 & \textbf{26.53} & 25.49 & 25.78 & \textbf{25.99}\\
BLIP-VQA & 65.06 & \textbf{70.04} & 69.36 & 64.57 & 68.29 & \textbf{68.91}\\
\bottomrule
\end{tabularx}
\end{table}
}

\newcommand{\ResponseBudgetTable}{%
\begin{table}[!t]
\centering\small
\caption{\textbf{Accuracy and answer length at a 4,096-token cap.} Fixed checkpoints. Ouro and Dory use 3,500 questions each. Huginn uses 1,000 questions, greedy decoding, and batch size 4. Bold: higher trained accuracy or fewer tokens. All response budgets and truncation rates appear in Appendix~\ref{sec:token-budget}.}
\label{tab:response-efficiency}\label{tab:huginn-budget-main}
\setlength{\tabcolsep}{1.2pt}\renewcommand{\arraystretch}{1.08}
\begin{tabularx}{\linewidth}{@{}lQQ|Q@{\hspace{10pt}}QQ|Q@{}}
\toprule
\tablegray
 & \multicolumn{3}{c}{\tablehead{Accuracy (\%)}} & \multicolumn{3}{c}{\tablehead{Mean tokens}}\\
\cmidrule(lr){2-4}\cmidrule(lr){5-7}
\tablegray
\tablehead{Model} & \tablehead{Base} & \tablehead{Full} & \tablehead{Shallow} & \tablehead{Base} & \tablehead{Full} & \tablehead{Shallow}\\
\midrule
Dory & 81.57 & 90.23 & \textbf{91.63} & 2,585 & 1,529 & \textbf{1,187}\\
Ouro & 69.97 & 76.03 & \textbf{76.26} & 1,740 & 1,170 & \textbf{1,048}\\
Huginn & 22.4 & 31.1 & \textbf{35.7} & 193 & \textbf{364} & 775\\
\bottomrule
\end{tabularx}
\end{table}
}

%% file: sec/experiment-floats-reuse.tex
\newcommand{\PredictionMaps}{%
\begin{figure}[!t]
\vspace{5pt}
\centering
\includegraphics[width=\columnwidth]{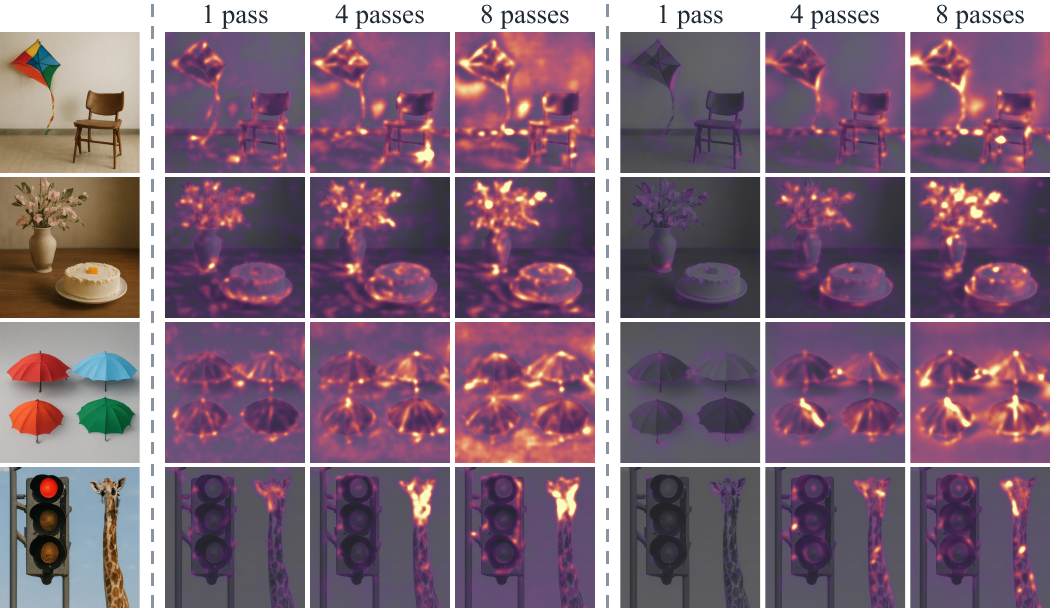}
\caption{\textbf{Shallow training changes deeper predictions.} Prediction differences from Base on identical noisy inputs after one-pass (left) or eight-pass (right) training. Columns show evaluation depths 1, 4, and 8; brighter regions indicate larger changes.}
\label{fig:reuse-depth}
\end{figure}
}

\newcommand{\DepthCurves}{%
\begin{figure*}[t]
\centering
\includegraphics[width=\textwidth]{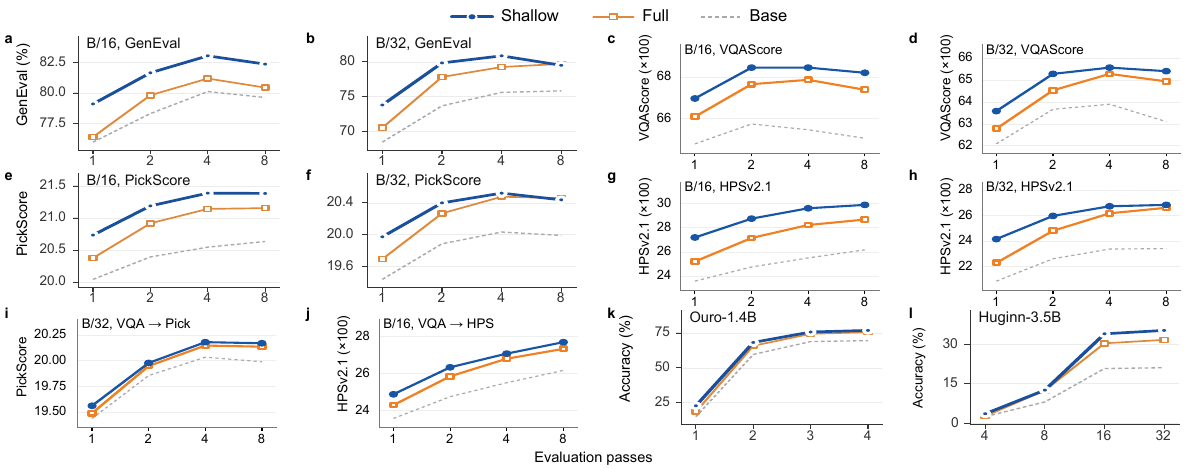}
\caption{\textbf{Performance across evaluation depths.} Matched training time; CFG 1 for images. (a,b) GenEval, averaged over two seeds. (c,d) VQAScore after VQAScore training. (e--h) PickScore and independent HPSv2.1 after PickScore training. (i,j) Independent PickScore on B/32 and HPSv2.1 on B/16 after VQAScore training. (k,l) Task accuracy; Shallow uses $d_{\mathrm{s}}=2$ for Ouro and $16$ for Huginn.}
\label{fig:depth-front}

\end{figure*}
}

\newcommand{\CompetenceTable}{%
\begin{table}[t]\centering\small
\ExperimentWeakBaseTable\end{table}
}

%% file: sec/experiment-float-competence.tex
\begin{figure*}[t]
\centering
\includegraphics[width=\linewidth]{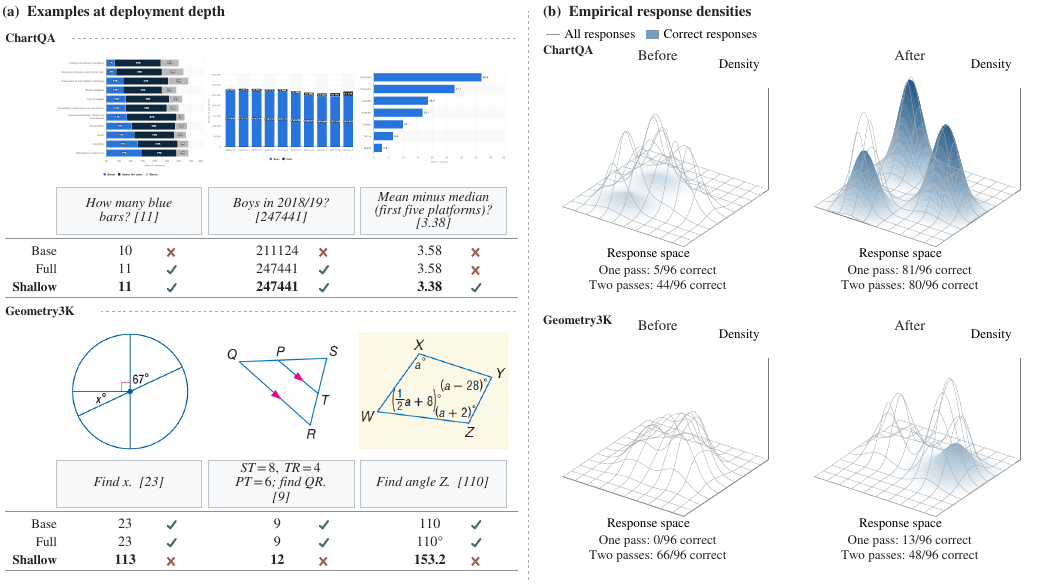}
\caption{\textbf{Shallow competence and reward guidance.} (a) Selected SenseNova-9B predictions at $D=2$ (greedy; references in brackets). (b) One-pass response densities for the same six questions before and after training: all responses (gray), correct responses (blue). Counts report correct answers among 96 samples at one and two passes.}
\label{fig:shallow-competence}
\vspace{7pt}
\end{figure*}

%% file: sec/conclusion.tex
\section{Conclusion}
\label{sec:conclusion}
Full-depth deployment does not always require full-depth reward fine-tuning. When shallow outputs provide informative reward differences, updating shared weights can improve deeper computation. These gains extend beyond the training depth. Shallow competence guides the choice of training depth. At fixed deployment depth, reusing the trained core across more passes further improves performance. No architectural changes or extra objectives are required. Together, these results support a plug-and-play approach to depth scaling: learn from informative shallow rewards, then reuse the updated core across recurrent passes at the intended deployment depth.

%% file: sec/appendix.tex
\clearpage

\definecolor{suppindexblue}{RGB}{54,82,105}
\newcommand{\suppindexsection}[2]{\par\addvspace{5pt}\noindent\hbox to\linewidth{\hyperref[#1]{\textbf{\makebox[2.2em][l]{\ref*{#1}}#2}}\hfil\hyperref[#1]{\textbf{\pageref*{#1}}}}\par}
\newcommand{\suppindexsubsection}[2]{\par\noindent\hbox to\linewidth{\hspace{2.2em}\hyperref[#1]{\makebox[3em][l]{\ref*{#1}}#2}\nobreak\hspace{0.6em}\leaders\hbox to0.65em{\hss\textcolor{black!40}{.}\hss}\hfill\nobreak\hspace{0.6em}\hyperref[#1]{\pageref*{#1}}}\par}
\twocolumn[{\begin{minipage}{\textwidth}
\begin{center}
\pdfbookmark[0]{Appendix}{appendix-start}
{\LARGE\bfseries Appendix}
\end{center}
\vspace{0.4em}
\begingroup
\hypersetup{linkcolor=suppindexblue}
\fontsize{10}{13}\selectfont
\noindent\textbf{Table of Contents}\par
\vspace{3pt}\hrule height0.4pt\vspace{4pt}
\suppindexsection{sec:detailed-protocol}{Experimental Details}
\suppindexsection{sec:all-comparisons}{Additional Results}
\suppindexsubsection{sec:all-pairs}{Paired Results and Task Breakdowns}
\suppindexsubsection{sec:supp-other-rewards}{Other Rewards}
\suppindexsubsection{sec:equal-update-controls}{Additional Training Controls}
\suppindexsubsection{sec:token-budget}{Response Budget}
\suppindexsection{sec:additional-results}{Weight-Reuse Diagnostics}
\suppindexsection{sec:qualitative}{Qualitative Examples}
\vspace{7pt}\hrule height0.4pt
\endgroup
\vspace{1.1em}
\end{minipage}}]

\appendix
\setcounter{dbltopnumber}{3}
\renewcommand{\dbltopfraction}{0.95}
\renewcommand{\textfraction}{0.05}
\renewcommand{\dblfloatpagefraction}{0.65}
\makeatletter\setlength{\@dblfptop}{0pt}\makeatother
\newcolumntype{C}[1]{>{\centering\arraybackslash}p{#1}}
\newcolumntype{R}{@{\extracolsep{\fill}}>{\raggedright\arraybackslash}p{7.5em}>{\raggedleft\arraybackslash}p{2.8em}>{\raggedleft\arraybackslash}p{2.5em}>{\raggedleft\arraybackslash}p{2.6em}|>{\raggedleft\arraybackslash}p{3.5em}C{2.8em}@{}}
\newcommand{\Z}{\phantom{0}}

\section{Experimental Details}
\label{sec:detailed-protocol}

\paragraph{Models and budgets.}
Table~\ref{tab:supp-config} lists depths and budgets; its Looped-DiT entries refer to GenEval training. Budgets are matched within each Full--Shallow pair, not across architectures. Image budgets are set by 400 one-pass updates, so model size and reward-evaluation cost produce different durations; language and multimodal runs use the stated per-model budgets. We initialize from released Looped-DiT exponential-moving-average (EMA) weights~\cite{loopeddit}, ByteDance/Ouro-1.4B-Thinking, NVIDIA-Nemotron-Labs-Dory1.0-4B-BF16, tomg-group-umd/huginn-0125, SenseNova-Loop-9B-Preview, and TierFlow/LoopVL. SenseNova jointly trains ChartQA and Geometry3K; AI2D uses a separate pair from the same released initialization.

Looped-DiT and Dory update their recurrent blocks directly. Ouro updates all parameters except its exit gate. Huginn, SenseNova, and LoopVL use low-rank adaptation (LoRA) with rank 32 and scaling parameter $\alpha=64$. Adapters cover Huginn's recurrent linear layers and input adapter; SenseNova's decoder layers 4--27, excluding its mHC modules; and LoopVL's H/L-stack linear layers. Other parameters are frozen in these LoRA runs. Huginn backpropagates through the last $\min(d,8)$ recurrences.

\begin{table}[!htb]
\captionsetup{font=small,skip=6pt}
\setlength{\heavyrulewidth}{0.6pt}
\setlength{\lightrulewidth}{0.3pt}
\centering\small
\setlength{\tabcolsep}{3pt}\renewcommand{\arraystretch}{1.10}
\caption{\textbf{Depths and GPU-hours per run.}}
\label{tab:supp-config}
\begin{tabular*}{\linewidth}{@{\extracolsep{\fill}}lccr@{}}
\toprule
\tablegray
\tablehead{\textbf{Model}} & \tablehead{\textbf{$d_{\mathrm{s}}$}} & \tablehead{\textbf{$D$}} & \tablehead{\textbf{GPU-hours}}\\
\midrule
Looped-DiT B/16 & 1 & 4 & 10 \\
Looped-DiT B/32 & 1 & 4 & 5 \\
Ouro-1.4B & 1, 2 & 4 & 20 \\
Dory-4B & 1 & 2 & 20 \\
Huginn-3.5B & 4, 16 & 32 & 20 \\
Huginn-3.5B (A800) & 8 & 32 & 20 \\
SenseNova-9B & 1 & 2 & 20 \\
LoopVL-1B & H2L2 & H2L3 & 5 \\
\bottomrule
\end{tabular*}
\end{table}

The additional eight-pass Huginn control uses four A800 GPUs. Base, Full, and the three shallow-depth models are evaluated on A800 with the same batch size of 32 per GPU, four workers, and frozen evaluation questions; Base and Full reproduce every original primary-task score.

\paragraph{Data and rewards.}
Table~\ref{tab:data-inventory} summarizes the datasets and evaluators. GenEval training uses 8,842 synthetic prompts and a separate 64-prompt probe covering object composition, counting, color, position, and color attribution. Normalized-text and structured object/count/color/relation matches are excluded across training, probe, and benchmark prompts; single-object prompts are evaluation-only.

For input $x$ and generated image $y$, the GenEval training reward is $r(x,y)=0.5r_{\mathrm{correct}}(x,y)+0.5r_{\mathrm{partial}}(x,y)$. Here $r_{\mathrm{correct}}\in\{0,1\}$ is the binary GenEval verdict and $r_{\mathrm{partial}}\in[0,1]$ gives partial credit for satisfying individual prompt requirements. Partial credit averages applicable count, color, and relation scores across required objects, with penalties for explicitly excluded objects. Both components use the same Mask2Former detector and CLIP color classifier.

Language training samples up to 3,000 distinct items per task without replacement, then shuffles the combined pool. Each task reaches this cap except ARC-Challenge (all 1,119 training items) and MBPP (all 474 non-test items). Huginn uses the five-task subset in Table~\ref{tab:data-inventory}. Exact sampling settings, release identifiers, and the detailed partial-reward definition are recorded in the accompanying reproducibility configuration.

GSM8K uses the main training and test splits; MATH training uses the subject-specific training splits, excluding normalized matches to MATH-500. Countdown uses the Countdown-Tasks-3to4 dataset: a seed-20261030 shuffle reserves 500 items for evaluation and the next 20,000 as the candidate training pool. Knights and Knaves concatenates the 2--8-person files in filename order separately within the released training and test splits. MBPP uses the full configuration, combining train, validation, and prompt splits for training and using test for evaluation. RLVR-IFEval supplies training items and Google's IFEval supplies evaluation items.

For SenseNova, joint image training uses 3,000 ChartQA questions and all 2,101 Geometry3K training questions, with relaxed and exact-answer accuracy, respectively. AI2D uses 2,496 training and 592 evaluation questions, with disjoint diagrams.

For Pick-a-Pic, we screen evaluation captions against both the training and probe pools. We flag punctuation-normalized exact matches, matching first comma-separated clauses of at least four words, or token-set Jaccard similarity $\geq 0.7$.

\paragraph{LoopVL configuration.}
We shuffle the ChartQA training split with seed 20261110 and take 15,700 questions for training and 300 for development. A development-set pilot selects the recipe for both methods: 32 prompts per update, 16 completions per prompt, learning rate $5\times10^{-5}$, temperature 1, and a 768-token cap. On two H800 GPUs, Shallow trains for 200 updates and Full receives the same training-time budget (Table~\ref{tab:supp-config}).

We evaluate the final adapters with greedy decoding, the released direct-answer prompt, and a 1,024-token cap. We report relaxed accuracy on 600 ChartQA test questions and accuracy on 592 held-out AI2D questions. AI2D is used only for evaluation.

\begin{table*}[!t]
\centering\small
\setlength{\tabcolsep}{4pt}\renewcommand{\arraystretch}{1.12}
\caption{\textbf{Datasets and evaluators.} T: Looped-DiT; S: SenseNova; L: LoopVL; O: Ouro; D: Dory; H: Huginn. Split construction and the Pick-a-Pic overlap check are described in the text.}
\label{tab:data-inventory}
\begin{tabular*}{\textwidth}{@{\extracolsep{\fill}}p{.48\textwidth}p{.22\textwidth}ccc@{}}
\toprule
\tablegray
\tablehead{Resource (source, year)} & \tablehead{Task / role} & \tablehead{Models} & \tablehead{Train} & \tablehead{Eval.}\\
\midrule
\tablegray
\multicolumn{5}{@{}l}{\tablehead{\textit{Image generation datasets}}}\\
GenEval-template training prompts & Compositional generation & T & $\checkmark$ & --\\
\href{https://arxiv.org/abs/2305.01569}{Pick-a-Pic v1 SFW captions (NeurIPS 2023)} & Human-preference prompts & T & $\checkmark$ & $\checkmark$\\
\href{https://proceedings.neurips.cc/paper_files/paper/2023/hash/f8ad010cdd9143dbb0e9308c093aff24-Abstract-Datasets_and_Benchmarks.html}{T2I-CompBench (NeurIPS 2023)} & Attribute binding & T & $\checkmark$ & $\checkmark$\\
\href{https://proceedings.neurips.cc/paper_files/paper/2023/hash/a3bf71c7c63f0c3bcb7ff67c67b1e7b1-Abstract-Datasets_and_Benchmarks.html}{GenEval (NeurIPS 2023)}, \href{https://arxiv.org/abs/2403.05135}{DPG-Bench (arXiv 2024)}, \href{https://github.com/KlingAIResearch/T2I-CoReBench}{T2I-CoReBench (ICLR 2026)} & Composition and prompt following & T & -- & $\checkmark$\\
\midrule
\tablegray
\multicolumn{5}{@{}l}{\tablehead{\textit{Multimodal and language datasets}}}\\
\href{https://aclanthology.org/2022.findings-acl.177/}{ChartQA (Findings of ACL 2022)}, \href{https://aclanthology.org/2021.acl-long.528/}{Geometry3K (ACL 2021)}, \href{https://arxiv.org/abs/1603.07396}{AI2D (ECCV 2016)} & Chart, geometry, and diagram questions (LoopVL trains on ChartQA) & S,L & $\checkmark$ & $\checkmark$\\
\href{https://arxiv.org/abs/2110.14168}{GSM8K (arXiv 2021)}, \href{https://huggingface.co/datasets/Jiayi-Pan/Countdown-Tasks-3to4}{Countdown, 3--4 numbers (Hugging Face 2025)}, \href{https://aclanthology.org/2025.ijcnlp-long.148/}{Knights \& Knaves (IJCNLP-AACL 2025)}, \href{https://arxiv.org/abs/1803.05457}{ARC-Challenge (arXiv 2018)} & Math, arithmetic search, logic, science & O,D,H & $\checkmark$ & $\checkmark$\\
\href{https://datasets-benchmarks-proceedings.neurips.cc/paper_files/paper/2021/hash/be83ab3ecd0db773eb2dc1b0a17836a1-Abstract-round2.html}{MATH (NeurIPS 2021)} for training, \href{https://huggingface.co/datasets/HuggingFaceH4/MATH-500}{MATH-500 (Hugging Face 2024)} for evaluation & Competition mathematics & O,D,H & $\checkmark$ & $\checkmark$\\
\href{https://arxiv.org/abs/2108.07732}{MBPP (arXiv 2021)} & Python code generation & O,D & $\checkmark$ & $\checkmark$\\
\href{https://huggingface.co/datasets/allenai/RLVR-IFeval}{RLVR-IFEval (Hugging Face 2024)} for training, \href{https://arxiv.org/abs/2311.07911}{IFEval (arXiv 2023)} for evaluation & Instruction following & O,D & $\checkmark$ & $\checkmark$\\
\midrule
\tablegray
\multicolumn{5}{@{}l}{\tablehead{\textit{Image scoring models}}}\\
\href{https://arxiv.org/abs/2511.21631}{Qwen3-VL-32B-Thinking (arXiv 2025)} & VLM judge & T & -- & $\checkmark$\\
\href{https://arxiv.org/abs/2305.01569}{PickScore (NeurIPS 2023)}, \href{https://arxiv.org/abs/2306.09341}{HPSv2.1 (HPSv2, arXiv 2023)} & Human-preference scorers & T & $\checkmark$ & $\checkmark$\\
\href{https://arxiv.org/abs/2404.01291}{VQAScore (ECCV 2024)}, \href{https://arxiv.org/abs/2104.08718}{CLIPScore (EMNLP 2021)} & Text--image alignment & T & $\checkmark$ & $\checkmark$\\
\href{https://github.com/christophschuhmann/improved-aesthetic-predictor}{LAION aesthetic predictor (code)} & Image aesthetics & T & $\checkmark$ & $\checkmark$\\
\bottomrule
\end{tabular*}
\end{table*}

\paragraph{Training.}
Table~\ref{tab:training-settings} summarizes the reward fine-tuning configuration.

\begin{table*}[!t]
\captionsetup{font=small,skip=6pt}
\setlength{\heavyrulewidth}{0.6pt}
\setlength{\lightrulewidth}{0.3pt}
\centering
\caption{\textbf{Reward fine-tuning settings.} Default settings; training depths and budgets appear in Table~\ref{tab:supp-config}. The B/16 seed-2 learning-rate exception is specified in Sec.~\ref{sec:seed2-reruns}.}
\label{tab:training-settings}
\begingroup
\small
\renewcommand{\arraystretch}{1.10}
\setlength{\tabcolsep}{3pt}
\begin{minipage}[t]{\dimexpr(\textwidth-\columnsep)/2\relax}
\vspace{0pt}
\textbf{(a) Looped-DiT}\par\smallskip
\begin{tabular*}{\linewidth}{@{\extracolsep{\fill}}lr@{}}
\toprule
\tablegray
\tablehead{\textbf{Setting}} & \tablehead{\textbf{Value}}\\
\midrule
Algorithm & DiffusionNFT~\cite{diffusionnft}\\
Optimizer & AdamW\\
Learning rate & $3\times10^{-5}$\\
Samples per prompt & 16\\
Denoising steps & 25\\
Prompts per update & 16\\
AdamW moment decays & 0.9, 0.999\\
Weight decay & 0\\
Reference-velocity coefficient & 0.01\\
Training CFG & 1\\
4-pass / 1-pass update time & 1.6 (B/16), 1.4 (B/32)\\
\bottomrule
\end{tabular*}
\end{minipage}\hfill
\begin{minipage}[t]{\dimexpr(\textwidth-\columnsep)/2\relax}
\vspace{0pt}
\textbf{(b) Language and multimodal models}\par\smallskip
\begin{tabular*}{\linewidth}{@{\extracolsep{\fill}}lr@{}}
\toprule
\tablegray
\tablehead{\textbf{Setting}} & \tablehead{\textbf{Value}}\\
\midrule
Algorithm & GRPO~\cite{grpo}\\
Loss & DAPO~\cite{dapo}\\
Samples per prompt & 8 (LoopVL: 16)\\
KL regularization & None\\
Prompts per update & 32\\
Ouro/Dory learning rate & $10^{-6}$\\
Ouro/Dory warm-up & 5 updates\\
\midrule
\tablegray
\multicolumn{2}{@{}l}{\tablehead{\textbf{Huginn and SenseNova}}}\\
Prompts per GPU & 8\\
Learning rate & $5\times10^{-5}$\\
Training temperature & 0.6\\
AdamW moment decays & 0.9, 0.99\\
Weight decay / gradient clip & 0 / 1\\
\bottomrule
\end{tabular*}
\end{minipage}
\endgroup
\end{table*}

\begin{table*}[!t]
\centering\small
\caption{\textbf{Language and multimodal evaluation settings.} Token caps are maximum response lengths; Temp. denotes sampling temperature and top-$p$ the nucleus-sampling probability threshold. Text items follow the fixed loader order; sampled decoding uses question-ID seeds.}
\label{tab:language-eval-protocol}
\setlength{\tabcolsep}{5pt}
\renewcommand{\arraystretch}{1.10}
\begin{tabular*}{\textwidth}{@{\extracolsep{\fill}}llrcrr@{}}
\toprule
\tablegray
 &  &  &  & \multicolumn{2}{c}{\tablehead{Token cap}}\\
\tablegray
\tablehead{Model} & \tablehead{Evaluation tasks} & \tablehead{Items / task} & \tablehead{Decoding} & \tablehead{Training} & \tablehead{Evaluation}\\
\midrule
Ouro / Dory & Text suite & 500 & Temp. 0.6, top-$p=0.95$ & 2,048 & 4,096\\
Huginn & Text suite & 200 & Greedy & 768 & 1,024\\
SenseNova & ChartQA, Geometry3K & 600 & Greedy & 768 & 1,024\\
 & AI2D & 592 & Greedy & 768 & 1,024\\
LoopVL & ChartQA & 600 & Greedy & 768 & 1,024\\
 & AI2D & 592 & Greedy & 768 & 1,024\\
\bottomrule
\end{tabular*}
\par\smallskip
\begin{minipage}{\textwidth}
\footnotesize
Knights and Knaves covers 2--6-person cases for Ouro/Dory and 2--3-person cases for Huginn. ChartQA and Geometry3K test items are shuffled with seed 20261105 before selecting 600 per task. The Ouro and Dory response-budget controls additionally use 8,192- and 16,384-token evaluation caps (Appendix~\ref{sec:token-budget}).
\end{minipage}
\end{table*}

The image budget sums rollout, reward, and update time over 400 one-pass updates, multiplied by the GPU count; it excludes initialization, probes, checkpoint saving, and final evaluation. Deeper arms stop after the first update that reaches this budget. GenEval pairs have two seeds, other-reward seeds are listed in Sec.~\ref{sec:supp-other-rewards}, and language and multimodal configurations have one seed each. GenEval, Ouro, Dory, SenseNova, and the original Huginn runs use four A100 GPUs. Ouro/Dory training temperatures are 0.6/1.0, respectively, with top-$p=1$. The B/16 seed-2 learning-rate exception is documented in Sec.~\ref{sec:seed2-reruns}.

\paragraph{Evaluation.}
GenEval~\cite{geneval} uses 553 prompts, four images each, 100 Euler steps, $512\times512$ resolution, and generation seed 0, at 1, 2, 4, and 8 passes under CFG 1. GenEval scores average the six category means. DPG-Bench~\cite{dpgbench} uses 1,065 prompts with four images in a $2\times2$ grid and the official mPLUG-large VQA evaluator, including its question-dependency rules. T2I-CoReBench~\cite{corebench} uses 1,080 prompts with Qwen3-VL-32B-Thinking: one image per prompt in Table~\ref{tab:reward-generalization}, and four in the equal-update and dense-reward controls. These images use the same Euler steps, resolution, and generation seed, at the depth and CFG reported in each table.

Section~\ref{sec:dense-independent} reports the maximum effect of answer completion on the overall score.

The separate Qwen3-VL~\cite{qwen3vl} judge evaluates all four GenEval images per prompt. It receives one metadata-derived yes/no question for each object, exact count, color, or spatial requirement, with greedy decoding. An image passes only if every answer is yes; unparseable answers are retried and count as no if unresolved. The initial response cap is 4,096 tokens, doubled for up to two retries. Overall accuracy is the unweighted mean over the six GenEval categories.

In Table~\ref{tab:reward-generalization}, PickScore, HPSv2.1, and VQAScore evaluate sample 0 of each of the same 553 GenEval prompts; scores are averaged over the 553 prompts, without category reweighting. We use PickScore v1, HPSv2.1, and CLIP-FlanT5-XL, respectively. VQAScore asks whether the image shows the prompt and scores the geometric mean of the token probabilities for ``Yes'' and its end token. CLIPScore uses $100$ times image--text cosine similarity from CLIP ViT-L/14-336, without clipping. Aesthetic scores use the \href{https://github.com/christophschuhmann/improved-aesthetic-predictor}{LAION v2 predictor} on normalized CLIP ViT-L/14 image features.

Table~\ref{tab:language-eval-protocol} summarizes language and chart/geometry evaluation. Each question receives one answer; suite scores are unweighted means over tasks. Task verifiers score the returned text, including responses that reach the token cap; truncation is recorded separately.

\paragraph{Response-density estimation.}
Fig.~\ref{fig:shallow-competence} uses three ChartQA and three Geometry3K questions, with 32 responses per question, checkpoint, and depth, with paired seeds, temperature 0.6, top-$p=1$, and a 1,024-token cap. Original task verifiers score every response, including truncations. Chunk-averaged MiniLM-L6 embeddings are projected by a task-specific principal component analysis (PCA) fit jointly across checkpoints and depths without correctness labels. The first two components together explain 58\% of the variance on ChartQA and 38\% on Geometry3K. Kernel densities use a shared pooled Scott bandwidth and height scale within each task; correct-response kernels are normalized by all 96 samples. Color intensity uses a common square-root scale.

At one pass, Geometry3K truncations fall from 84/96 before training to 6/96 after training, and ChartQA truncations fall from 38/96 to 0/96. At two passes the corresponding counts are 20 to 16 and 3 to 0.

\paragraph{Statistics.}
We use paired 95\% bootstrap intervals at deployment depth, clustering GenEval images by prompt and stratifying language suites by task. They quantify evaluation-item uncertainty, not training-seed variability. Transfer and superiority require the Shallow-minus-Base and Shallow-minus-Full lower bounds, respectively, to exceed zero. Matching requires the latter to exceed $-\varepsilon$. We set $\varepsilon$ to one percentage point for accuracy; for other rewards, it is 10\% of the Full-minus-Base point gain if its interval is above zero, otherwise zero. For PickScore, the margin is 10\% of the absolute Full-minus-Base gain. Intervals excluding zero indicate significant differences.

\section{Additional Results}
\label{sec:all-comparisons}

Unless a table lists evaluation passes, scores are at the deployment depth $D$. Bold marks the higher trained score; in Tables~\ref{tab:verdicts} and~\ref{tab:verdicts-mm}, $^{*}$ marks a score significantly higher than the other arm's (paired test, 95\%).

\subsection{Paired Results and Task Breakdowns}
\label{sec:all-pairs}

\begin{table*}[!t]
\captionsetup{font=small,skip=6pt}
\setlength{\heavyrulewidth}{0.6pt}
\setlength{\lightrulewidth}{0.3pt}
\small
\setlength{\tabcolsep}{3pt}\renewcommand{\arraystretch}{1.10}
\begin{minipage}[t]{\dimexpr(\textwidth-\columnsep)/2\relax}
\centering
\caption{\textbf{Image-generation pairs.} GenEval (\%) with $d_{\mathrm{s}}=1$ and $D=4$, at CFG 1. Match uses the paired one-point margin defined in Appendix~\ref{sec:detailed-protocol}.}
\label{tab:verdicts}
\begin{tabular*}{\linewidth}{R}
\toprule
\tablegray
 & \multicolumn{2}{c}{\tablehead{Base}} &  &  & \\
\cmidrule(lr){2-3}
\tablegray
 & \tablehead{\textbf{at $d_{\mathrm{s}}$}} & \tablehead{\textbf{at $D$}} & \tablehead{\textbf{Full}} & \tablehead{\textbf{Shallow}} & \tablehead{\textbf{Match}}\\
\midrule
\tablegray
\multicolumn{6}{@{}l}{\tablehead{\textbf{Looped-DiT B/16}}}\\
Seed 1 & 76.0 & 80.1 & 81.0 & \textbf{83.6}\rlap{\sig} & \checkmark\\
Seed 2 & 76.0 & 80.1 & 81.3 & \textbf{82.4} & \checkmark\\
\midrule
\tablegray
\multicolumn{6}{@{}l}{\tablehead{\textbf{Looped-DiT B/32}}}\\
Seed 1 & 68.4 & 75.6 & 79.5 & \textbf{81.1}\rlap{\sig} & \checkmark\\
Seed 2 & 68.4 & 75.6 & 79.0 & \textbf{80.6}\rlap{\sig} & \checkmark\\
\bottomrule
\end{tabular*}
\end{minipage}\hfill
\begin{minipage}[t]{\dimexpr(\textwidth-\columnsep)/2\relax}
\centering
\caption{\textbf{Multimodal pairs.} Accuracy (\%). The indented rows are the jointly trained chart-and-geometry tasks. Match uses the paired statistical criterion, not the point-score ranking.}
\label{tab:verdicts-mm}
\begin{tabular*}{\linewidth}{R}
\toprule
\tablegray
 & \multicolumn{2}{c}{\tablehead{Base}} &  &  & \\
\cmidrule(lr){2-3}
\tablegray
 & \tablehead{\textbf{at $d_{\mathrm{s}}$}} & \tablehead{\textbf{at $D$}} & \tablehead{\textbf{Full}} & \tablehead{\textbf{Shallow}} & \tablehead{\textbf{Match}}\\
\midrule
\tablegray
\multicolumn{6}{@{}l}{\tablehead{\textbf{SenseNova-9B, $d_{\mathrm{s}}=1$, $D=2$}}}\\
Chart + geometry & 22.5 & 69.5 & \textbf{77.9} & 76.3 & $\times$\\
\quad ChartQA & 44.5 & 76.3 & 87.2 & \textbf{88.7} & \checkmark\\
\quad Geometry3K & \Z0.5 & 62.7 & \textbf{68.7}\rlap{\sig} & 64.0 & $\times$\\
AI2D & 39.2 & 83.6 & 83.4 & \textbf{85.5} & \checkmark\\
\midrule
\tablegray
\multicolumn{6}{@{}l}{\tablehead{\textbf{LoopVL-1B, H800; $d_{\mathrm{s}}$: H2L2, $D$: H2L3}}}\\
ChartQA & 65.7 & 76.3 & 76.3 & \textbf{77.3} & $\times$\\
AI2D & 63.5 & 75.2 & 72.5 & \textbf{75.5}\rlap{\sig} & $\checkmark$\\
\bottomrule
\end{tabular*}
\end{minipage}
\end{table*}

\begin{table*}[!t]
\captionsetup{font=small,skip=6pt}
\setlength{\heavyrulewidth}{0.6pt}
\setlength{\lightrulewidth}{0.3pt}
\centering\small
\setlength{\tabcolsep}{3pt}\renewcommand{\arraystretch}{1.10}
\caption{\textbf{GenEval by tag.} Scores (\%) at $D=4$, CFG 1, for each training seed. Bold compares Full and Shallow within each seed; displayed ties are both bold.}
\label{tab:supp-per-tag}
\begin{tabular*}{\textwidth}{@{\extracolsep{\fill}}lrrrrrrr@{}}
\toprule
\tablegray
 & \tablehead{\textbf{Single object}} & \tablehead{\textbf{Two objects}} & \tablehead{\textbf{Counting}} & \tablehead{\textbf{Colors}} & \tablehead{\textbf{Position}} & \tablehead{\textbf{Color attribution}} & \tablehead{\textbf{Mean}}\\
\midrule
\tablegray
\multicolumn{8}{@{}l}{\tablehead{\textbf{Looped-DiT B/16}}}\\
Base & 98.1 & 89.4 & 65.9 & 87.0 & 71.5 & 68.8 & 80.1\\
Full, seed 1 & 98.4 & 90.2 & 67.8 & \textbf{89.9} & 72.3 & 67.8 & 81.0\\
Shallow, seed 1 & \textbf{99.1} & \textbf{93.4} & \textbf{71.9} & \textbf{89.9} & \textbf{75.8} & \textbf{71.8} & \textbf{83.6}\\
Full, seed 2 & 98.8 & 90.4 & 68.4 & \textbf{90.7} & 71.8 & \textbf{67.8} & 81.3\\
Shallow, seed 2 & \textbf{99.4} & \textbf{90.9} & \textbf{71.6} & 89.9 & \textbf{75.5} & 67.3 & \textbf{82.4}\\
\midrule
\tablegray
\multicolumn{8}{@{}l}{\tablehead{\textbf{Looped-DiT B/32}}}\\
Base & 97.8 & 85.6 & 60.0 & 85.9 & 71.5 & 52.8 & 75.6\\
Full, seed 1 & 99.1 & \textbf{90.2} & 65.3 & \textbf{90.7} & 74.0 & 58.0 & 79.5\\
Shallow, seed 1 & \textbf{99.4} & 89.9 & \textbf{70.9} & 89.4 & \textbf{76.0} & \textbf{61.3} & \textbf{81.1}\\
Full, seed 2 & \textbf{99.1} & 87.6 & 67.2 & 87.0 & 73.8 & 59.3 & 79.0\\
Shallow, seed 2 & 98.8 & \textbf{90.9} & \textbf{69.4} & \textbf{87.8} & \textbf{75.8} & \textbf{61.0} & \textbf{80.6}\\
\bottomrule
\end{tabular*}
\par\vspace{8pt}

\captionsetup{font=small,skip=6pt}
\setlength{\heavyrulewidth}{0.6pt}
\setlength{\lightrulewidth}{0.3pt}
\centering\small
\setlength{\tabcolsep}{3pt}\renewcommand{\arraystretch}{1.10}
\caption{\textbf{Language accuracy by task.} Accuracy (\%). Means use each model's training-task suite. Huginn uses a five-task suite; dashes mark tasks outside that suite. Bold marks the highest trained score within each model, including ties.}
\label{tab:supp-per-task}
\begin{tabular*}{\textwidth}{@{\extracolsep{\fill}}lrrrrrrrr@{}}
\toprule
\tablegray
 & \tablehead{\textbf{GSM8K}} & \tablehead{\textbf{MATH-500}} & \tablehead{\textbf{Countdown}} & \tablehead{\textbf{K\&K}} & \tablehead{\textbf{ARC-C}} & \tablehead{\textbf{MBPP}} & \tablehead{\textbf{IFEval}} & \tablehead{\textbf{Mean}}\\
\midrule
\tablegray
\multicolumn{9}{@{}l}{\tablehead{\textbf{Ouro-1.4B, $D=4$}}}\\
Base & 92.8 & 75.6 & 54.4 & 74.2 & 90.8 & 67.0 & 31.8 & 69.5\\
Full & \textbf{95.0} & 84.8 & 64.8 & \textbf{87.0} & 89.8 & 70.8 & 37.0 & 75.6\\
Shallow, $d_{\mathrm{s}}=1$ & 94.4 & \textbf{87.8} & 61.0 & 80.2 & \textbf{92.6} & \textbf{71.2} & 37.6 & 75.0\\
Shallow, $d_{\mathrm{s}}=2$ & 94.6 & \textbf{87.8} & \textbf{70.6} & \textbf{87.0} & 91.4 & 63.8 & \textbf{42.6} & \textbf{76.8}\\
\midrule
\tablegray
\multicolumn{9}{@{}l}{\tablehead{\textbf{Dory-4B, $D=2$}}}\\
Base & 92.2 & 84.4 & 83.2 & 80.8 & 90.8 & 77.4 & 61.4 & 81.5\\
Full & 95.0 & 92.8 & \textbf{86.6} & 97.0 & \textbf{94.0} & 83.4 & 83.8 & 90.4\\
Shallow, $d_{\mathrm{s}}=1$ & \textbf{95.2} & \textbf{94.0} & 85.6 & \textbf{99.0} & 93.6 & \textbf{87.8} & \textbf{87.0} & \textbf{91.7}\\
\midrule
\tablegray
\multicolumn{9}{@{}l}{\tablehead{\textbf{Huginn-3.5B, $D=32$}}}\\
Base & 30.0 & 19.0 & \Z1.0 & 22.0 & 33.5 & -- & -- & 21.1\\
Full & \textbf{52.5} & \textbf{27.0} & 11.5 & 24.0 & 43.5 & -- & -- & 31.7\\
Shallow, $d_{\mathrm{s}}=4$ & 24.5 & \Z8.0 & \Z0.5 & 12.5 & 23.0 & -- & -- & 13.7\\
Shallow, $d_{\mathrm{s}}=8$ & 45.5 & 21.0 & 11.5 & 20.0 & \textbf{53.0} & -- & -- & 30.2\\
Shallow, $d_{\mathrm{s}}=16$ & 45.5 & 26.0 & \textbf{21.5} & \textbf{35.0} & 48.5 & -- & -- & \textbf{35.3}\\
\bottomrule
\end{tabular*}
\end{table*}

\AppendixCompleteControls

\paragraph{Second training seed.}
\label{sec:seed2-reruns}

At $3\times10^{-5}$, the initial B/16 seed-2 Full run finished more than five percentage points below Base at its training depth. The reported Full run uses $10^{-5}$. Shallow meets the matching criterion against this comparator. Its independent DPG-Bench and Qwen3-VL gains over Base recur in this seed, whereas neither B/32 arm shows significant gains on these evaluators.

\subsection{Other Rewards}
\label{sec:supp-other-rewards}

\paragraph{Experimental configuration.}
We train Looped-DiT B/16 and B/32 with PickScore~\cite{pickscore}, HPSv2.1~\cite{hpsv2}, the \href{https://github.com/christophschuhmann/improved-aesthetic-predictor}{LAION aesthetic predictor}, VQAScore~\cite{vqascore}, and CLIPScore~\cite{clipscore} on 19,215 captions from the Pick-a-Pic v1 safe-for-work (SFW) training subset. We normalize whitespace, remove exact normalized duplicates and GenEval/DPG prompt matches, and retain ASCII captions of 3--60 words without URLs. A seed-20261103 shuffle separates the 19,215 training, 64 probe, and 400 evaluation captions. Bootstrapping Language--Image Pretraining (BLIP)-based VQA uses the color, shape, and texture binding tasks of T2I-CompBench~\cite{t2icompbench}: 1,993 deduplicated training prompts and a disjoint 66-prompt probe, selected with seed 20261110. Shallow trains at one pass for 400 updates; Full trains at four passes with a matched training-time budget. Each pair uses GPUs of the same type (four per arm, or two for the H800 CLIPScore controls); the B/16 PickScore contention exception is noted below. Hardware and update counts are recorded in the accompanying reproducibility configuration. Evaluation uses 400 held-out captions with four images each, or 900 T2I-CompBench validation prompts for BLIP-VQA, at 1, 2, 4, and 8 passes.

HPSv2.1 uses three training seeds for B/16 and two for B/32; aesthetic, VQAScore, and CLIPScore use two seeds per backbone. PickScore and BLIP-VQA use one.

\paragraph{Model selection and score distributions.}
Fig.~\ref{fig:second-reward-dist} shows gains in four-image mean scores on 400 held-out prompts. Gaussian densities share bandwidth, gain-axis limits, and width scale within each metric across both backbones and all depths. Each violin spans its observed minimum to maximum; all 400 prompt-level gains are retained. PickScore uses final models. For other rewards, each arm selects the checkpoint with the highest probe score at its training depth: one pass for Shallow and four for Full. Probes use 64 captions (66 prompts for BLIP-VQA), disjoint from evaluation, with four fixed-noise images per prompt, every 50 updates and at the end; ties favor the later checkpoint. This rule was fixed before evaluation. GenEval and all dense-reward comparisons also use final models.

\paragraph{Reward comparisons.}
PickScore meets the matching criterion on both backbones and scorers, including the overlap-screened subset. B/16 Full shared GPUs during training, so this pair does not establish a compute-efficiency advantage.

\paragraph{Dense reward at every pass.}
Shallow and both dense variants use the same B/16 Base, training prompts, VQAScore reward, seed, learning rate ($3\times10^{-5}$), GPU-time budget, and evaluation protocol. Both dense variants normalize rewards within each prompt and depth and average the four NFT objectives. Dense-shared branches from one four-pass trajectory at the final Euler step, so its shallower exits are off-policy. Dense-own starts each depth from the same noise and runs a separate on-policy trajectory. Caption scores use four images per caption on 400 held-out captions. Table~\ref{tab:dense-ablation}(b) uses the final checkpoints from these new runs, whereas Table~\ref{tab:reward-depth} selects the VQAScore models by probe score.

\input{sec/additional-controls}

\subsection{Response Budget}
\label{sec:token-budget}

\paragraph{Fresh-generation budget control.}
Table~\ref{tab:dory-budgets} evaluates Dory's fixed final models at $D=2$ on the same 500 questions from each of seven tasks. We generate answers independently at each cap with temperature 0.6, top-$p=0.95$, identical question-ID seeds, and a common inference environment. Shallow exceeds Full significantly at 4k and meets the one-point matching criterion at 8k and 16k. At 16k, neither trained model significantly exceeds Base; Shallow uses 24.1\% fewer output tokens than Full.

\begin{table}[!htbp]
\centering\small
\caption{\textbf{Dory response-budget control.} Fresh generation at $D=2$ on the same 3,500 questions, using fixed final models. Accuracy and truncation are percentages; length is the mean number of generated tokens over all answers. }
\label{tab:dory-budgets}
\setlength{\tabcolsep}{5pt}
\begin{tabular*}{\linewidth}{@{\extracolsep{\fill}}llrrr@{}}
\toprule
\tablegray
\tablehead{Token cap} & \tablehead{Method} & \tablehead{Accuracy} & \tablehead{Length} & \tablehead{Truncated}\\
\midrule
4,096 & Base & 81.57 & 2,585 & 28.57\\
4,096 & Full & 90.23 & 1,529 & 9.66\\
4,096 & Shallow & \textbf{91.63} & 1,187 & 6.37\\
\midrule
8,192 & Base & 92.63 & 3,188 & 7.66\\
8,192 & Full & 93.97 & 1,752 & 3.20\\
8,192 & Shallow & \textbf{94.20} & 1,340 & 2.29\\
\midrule
16,384 & Base & 95.94 & 3,470 & 1.46\\
16,384 & Full & 95.51 & 1,899 & 1.11\\
16,384 & Shallow & \textbf{95.60} & 1,442 & 0.66\\
\bottomrule
\end{tabular*}
\end{table}

\paragraph{Ouro across response budgets.}
The same fresh-generation control for Ouro uses the final two-pass Shallow checkpoint and evaluates all three methods at $D=4$ (Table~\ref{tab:ouro-budgets}). At all three caps, Shallow significantly exceeds Base and matches Full without a significant lead. At 16k, it uses 9.7\% fewer output tokens than Full.

\begin{table}[!htbp]
\centering\small
\caption{\textbf{Ouro response-budget control.} Fresh generation at $D=4$; Shallow trains at two passes. Accuracy and truncation are percentages; length is mean output tokens. Bold marks the higher trained score, not significance.}
\label{tab:ouro-budgets}
\setlength{\tabcolsep}{5pt}
\begin{tabular*}{\linewidth}{@{\extracolsep{\fill}}llrrr@{}}
\toprule
\tablegray
\tablehead{Token cap} & \tablehead{Method} & \tablehead{Accuracy} & \tablehead{Length} & \tablehead{Truncated}\\
\midrule
4,096 & Base & 69.97 & 1,740 & 17.74\\
4,096 & Full & 76.03 & 1,170 & 9.71\\
4,096 & Shallow & \textbf{76.26} & 1,048 & 9.03\\
\midrule
8,192 & Base & 73.57 & 2,296 & 11.14\\
8,192 & Full & 77.43 & 1,536 & 7.23\\
8,192 & Shallow & \textbf{77.66} & 1,384 & 6.80\\
\midrule
16,384 & Base & 75.26 & 3,057 & 8.17\\
16,384 & Full & 77.89 & 2,008 & 5.20\\
16,384 & Shallow & \textbf{78.77} & 1,814 & 5.23\\
\bottomrule
\end{tabular*}
\end{table}

\paragraph{Huginn across response budgets.}
Table~\ref{tab:huginn-budgets} varies the cap on the same checkpoints and 1,000 questions as Table~\ref{tab:huginn-budget-main}, with greedy decoding at $D=32$, four A100 workers, and batches of four. This is a separate evaluation cohort from the A800, batch-32 depth control. The 4k control extends the rotary-position lookup without changing its frequencies or existing positions.

\begin{table}[!ht]
\centering\small
\caption{\textbf{Huginn response-budget control.} Fixed checkpoints at $D=32$, 1,000 questions. Accuracy and truncation are percentages.}
\label{tab:huginn-budgets}
\begin{tabular*}{\linewidth}{@{\extracolsep{\fill}}llrrr@{}}
\toprule\tablegray
\tablehead{Cap} & \tablehead{Model} & \tablehead{Accuracy} & \tablehead{Mean tokens} & \tablehead{Truncated}\\
\midrule
1,024 & Base & 21.8 & 103 & 2.3\\
 & Full & 32.1 & 207 & 5.0\\
 & Shallow & \textbf{35.5} & 320 & 16.4\\
\midrule
2,048 & Base & 21.8 & 127 & 2.3\\
 & Full & 32.0 & 256 & 4.7\\
 & Shallow & \textbf{35.6} & 485 & 16.0\\
\midrule
4,096 & Base & 22.4 & 193 & 2.8\\
 & Full & 31.1 & 364 & 5.0\\
 & Shallow & \textbf{35.7} & 775 & 15.1\\
\bottomrule
\end{tabular*}
\end{table}

\section{Weight-Reuse Diagnostics}
\label{sec:additional-results}

\paragraph{Equal-count half-depth substitution.}
The equal-count controls in Table~\ref{tab:parameter-reuse}(a) replace either passes 1--2 or passes 3--4. B/16 and Ouro use the same evaluation cohorts as panels (b,c). For B/32, Base, both placements, and all-pass reuse are reevaluated together on A100 with the original checkpoint and generation settings; this cohort is separate from the A800 results in (b,c). Outside the recurrent core, image models use Base parameters and Ouro uses its trained parameters in both mixed conditions. We predefine last-two minus first-two contrasts for B/16, B/32, and Ouro, using 50,000 paired prompt bootstrap replicates with Bonferroni correction across the three models; image resampling is stratified by category and keeps all four samples \mbox{from a prompt together}.

\paragraph{Single-position and prefix substitution.}
At $D=4$, each image backbone's seed-1 final checkpoint is evaluated with the trained core at one position, a prefix of positions, or all positions (Table~\ref{tab:parameter-reuse}(b,c)). All conditions use the same untied representation, Base non-core parameters, 553 prompts, four images per prompt, paired generation seeds, CFG 1, and 100 Euler steps on A800. Placement applies at every denoising step. Prefix controls reuse the matched first-only and all-pass endpoints.

We use 50,000 category-stratified paired prompt bootstraps, keeping each prompt's images together. Single-position tests apply Bonferroni correction to 15 pairwise contrasts per backbone; prefix tests correct the three adjacent contrasts and the endpoint contrast across both backbones (eight total). All-pass reuse exceeds each single placement, and both prefix endpoint gains remain significant; adjacent gains are unresolved. B/32 favors pass 1 over passes 2 and 3; none of the single positions differs significantly from another on B/16. These tests hold deployment depth fixed and quantify evaluation-prompt uncertainty.

For Ouro, the matched single-position and prefix evaluations use the original one-pass-trained checkpoint on four A100 GPUs, with 3,500 fixed questions (500 per task), $D=4$, temperature 0.6, top-$p=0.95$, and a 4,096-token cap. Question-specific seeds and decoding are identical across placements. Non-core parameters remain trained in every mixed condition; pure Base is evaluated separately. Task-stratified paired bootstraps use 50,000 replicates, with Bonferroni correction separately for the four all-pass versus single-position contrasts and the four prefix contrasts. All-pass reuse exceeds each single position; the prefix endpoint and three-to-four-pass gains survive correction.

\paragraph{Prediction-change maps.}
For Fig.~\ref{fig:reuse-depth}, we use two one-pass Base samples for each of 64 held-out B/16 prompts, add noise at a random level, and compare trained and Base predictions on identical inputs at 1, 4, and 8 passes.

\clearpage
\onecolumn
\noindent\begin{minipage}{\textwidth}
\section{Qualitative Examples}
\label{sec:qualitative}

\paragraph{Qualitative examples.}
The GenEval examples in Fig.~\ref{fig:showcase} show cases corrected only by Shallow. Figures~\ref{fig:vis-dpg} and~\ref{fig:vis-dpg-b} supplement the DPG-Bench results in Table~\ref{tab:main-results}, using prompts on which Shallow outperforms both alternatives. The benchmark scores in the main text use all evaluation prompts.

\begin{center}\begin{minipage}{\linewidth}\captionsetup{hypcap=false}
\centering
\includegraphics[width=\linewidth,height=.79\textheight,keepaspectratio]{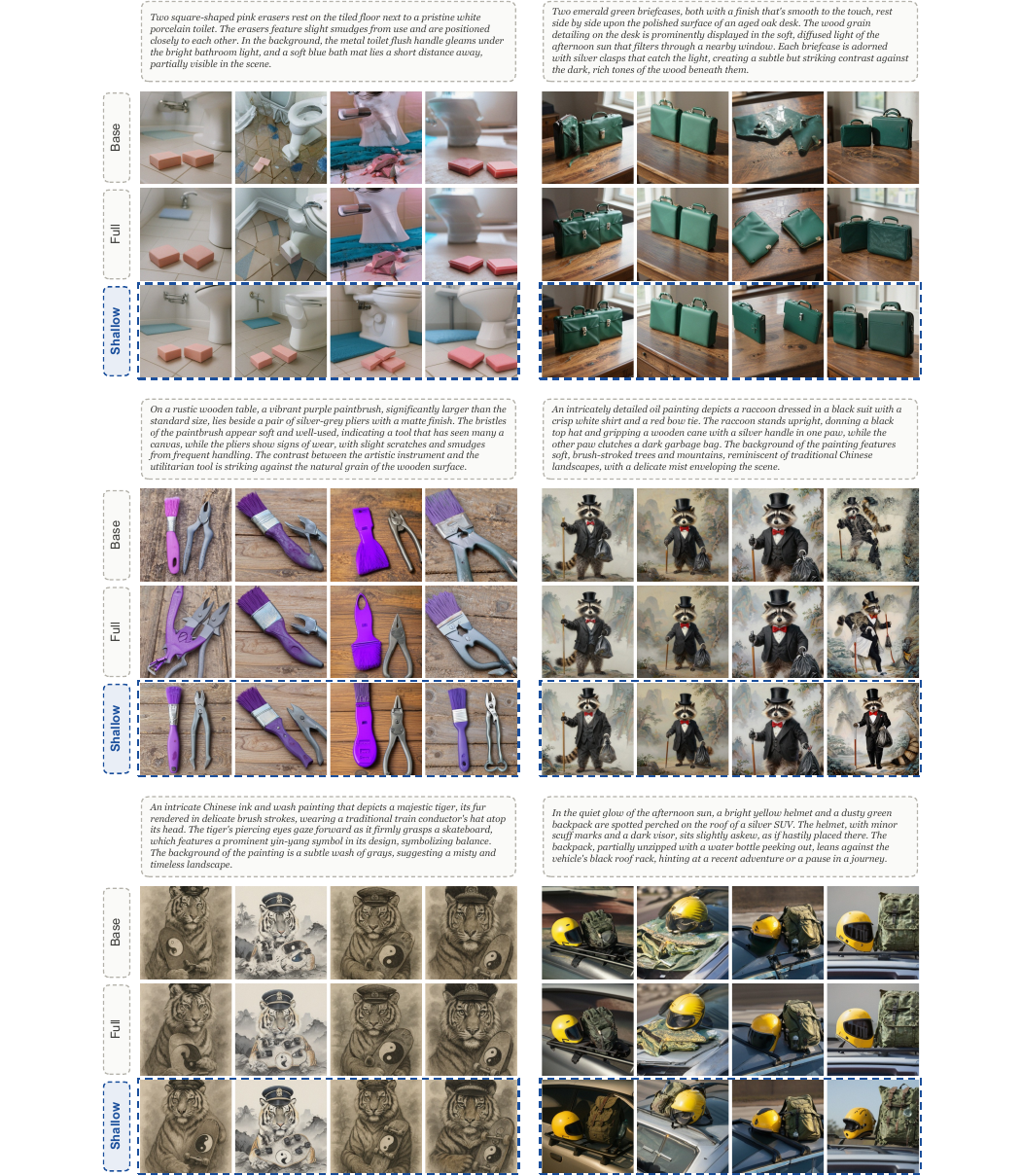}
\captionof{figure}{\textbf{DPG-Bench examples.} B/16, seed 1, $D=4$, CFG 1. Each prompt has four samples per method. Selected cases from the DPG-Bench experiment in Table~\ref{tab:main-results}; selection criteria are described in Appendix~\ref{sec:qualitative}.}
\label{fig:vis-dpg}
\end{minipage}\end{center}
\end{minipage}\par

\clearpage

\begin{center}\begin{minipage}{\linewidth}\captionsetup{hypcap=false}
\centering
\includegraphics[width=\linewidth,height=.73\textheight,keepaspectratio]{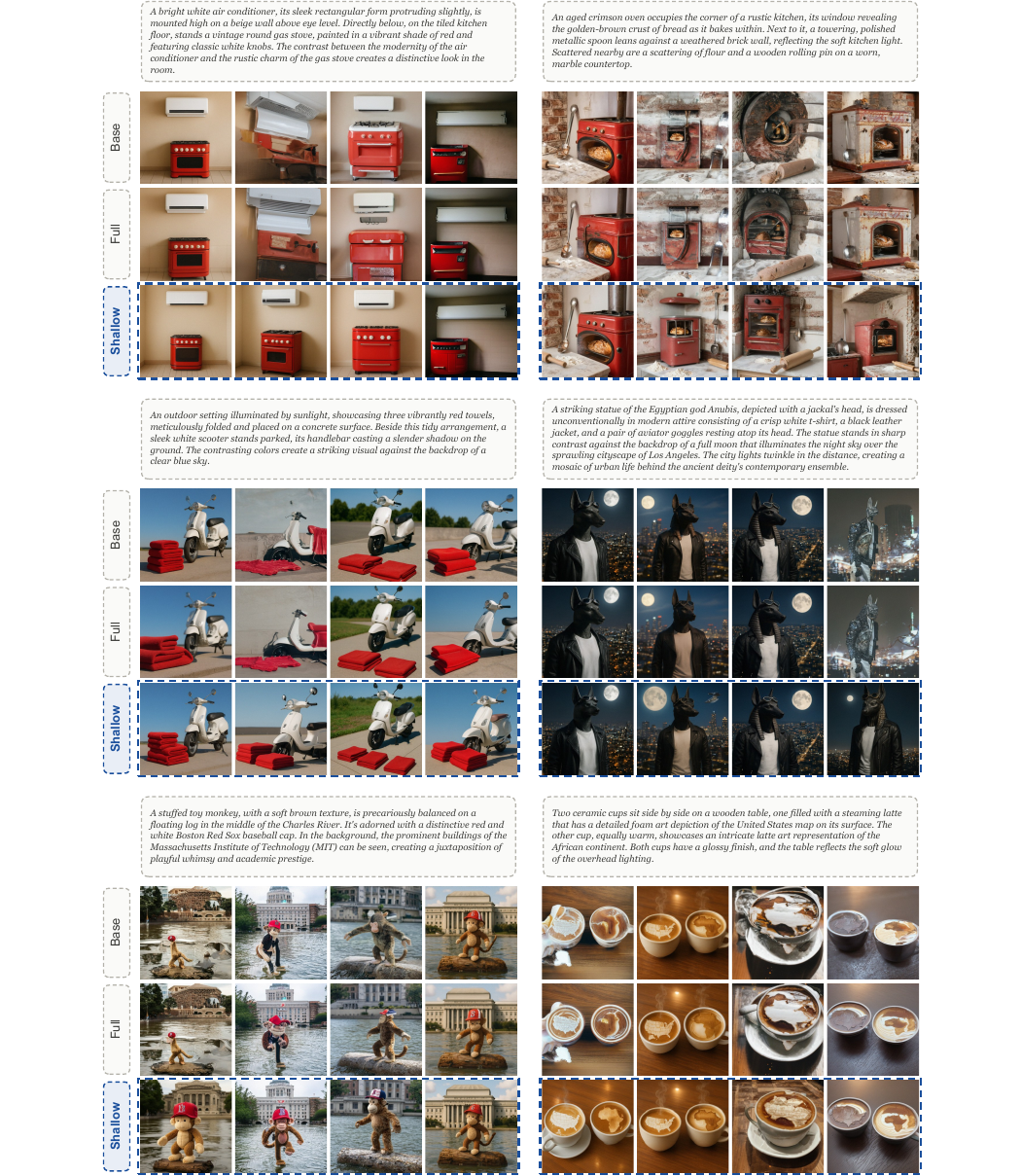}
\captionof{figure}{\textbf{DPG-Bench examples, continued.} Six additional prompts, with the same selection and settings as Fig.~\ref{fig:vis-dpg}.}
\label{fig:vis-dpg-b}
\end{minipage}\end{center}

%% file: sec/additional-controls.tex
\subsection{Additional Training Controls}
\label{sec:equal-update-controls}
The GenEval Full models continue from their original final models (249 updates for B/16 and 283 for B/32) to 400 updates on A800 GPUs. We restore the recurrent parameters and AdamW state, retaining the original learning rate, training seed, and absolute-update sampling schedule. Base, Full, and Shallow are evaluated together at $D=4$, CFG 1, using 100 Euler steps and four images per prompt. We use one training seed per backbone.

\paragraph{Additional dense-reward evaluations.}
\label{sec:dense-independent}
Table~\ref{tab:dense-ablation}(b) reports the B/16 VQAScore-trained final models across seven metrics. T2I-CoReBench uses four images for each of 1,080 prompts; Qwen3-VL judges all four images from each of the 553 GenEval prompts. BLIP-VQA evaluates attribute binding on the same 400 held-out captions used for the caption evaluations; these caption scores are separate from the benchmark used in Table~\ref{tab:reward-depth}.

All methods use the same completion rule for unresolved T2I-CoReBench answers. Changing every affected answer can shift an overall score by at most 0.024 points.